\documentclass{article}

\usepackage{microtype}
\usepackage{graphicx}
\usepackage{subcaption}
\usepackage{booktabs}

\usepackage[hyperfootnotes=false]{hyperref}

\usepackage[preprint]{icml2027}
\usepackage{etoolbox}

\makeatletter
\patchcmd{\printAffiliationsAndNotice}{\ \\ \Notice@String}{}{}
  {\PackageError{preprint}{Could not remove the ICML notice}{Check the ICML style file.}}
\makeatother

\hypersetup{pdfsubject={Preprint on perceptive humanoid control}}

\usepackage{amsmath}
\usepackage{amssymb}
\usepackage{mathtools}
\usepackage{amsthm}
\usepackage{xcolor}
\usepackage{algorithm}
\usepackage{algorithmic}
\usepackage{multirow}
\usepackage{enumitem}
\usepackage{placeins} 
\usepackage{tikz}
\usetikzlibrary{arrows.meta,positioning,calc,fit}

\usepackage[capitalize,noabbrev]{cleveref}

\graphicspath{{figures/}}

\newif\ifdraft
\drafttrue

\definecolor{placeholderframe}{HTML}{B45309}
\definecolor{placeholderfill}{HTML}{FFF3DC}

\newcommand{\sg}{\operatorname{sg}}           
\newcommand{\wm}{f_{\omega}}                  
\newcommand{\policy}{\pi_{\theta}}            
\newcommand{\critic}{V_{\psi}}                
\newcommand{\terrain}{\phi}                   
\newcommand{\simctx}{\xi}                     
\newcommand{\render}{\mathcal{R}}            
\newcommand{\E}{\mathbb{E}}
\newcommand{\R}{\mathbb{R}}

\newcommand{\php}{PHP}

\draftfalse

\icmltitlerunning{Super Visual Mimic: Learning Perceptive Humanoid Control in Hours}

\begin{document}

\raggedbottom

\twocolumn[
  \icmltitle{Super Visual Mimic: Learning Perceptive Humanoid Control in Hours}

  \icmlsetsymbol{equal}{*}
  \begin{icmlauthorlist}
    \icmlauthor{Yilang Liu}{equal,yale}\quad
    \icmlauthor{Haoxiang You}{equal,yale}\quad
    \icmlauthor{Xihang Yu}{equal,mit}\quad
    \icmlauthor{Eric Yang Yu}{equal,mit}\quad
    \icmlauthor{Yandong Ji}{ucsd}\par\vspace{4pt}
    \icmlauthor{Songyuan Zhang}{mit}\quad
    \icmlauthor{Jaeyoun Choi}{mit}\quad
    \icmlauthor{Zeyu Shen}{princeton}\quad
    \icmlauthor{Luca Carlone}{mit}\quad
    \icmlauthor{Chuchu Fan}{mit}\quad
    \icmlauthor{Ian Abraham}{yale}
  \end{icmlauthorlist}

  \icmlaffiliation{yale}{Yale University, New Haven, CT, USA}
  \icmlaffiliation{mit}{Massachusetts Institute of Technology, Cambridge, MA, USA}
  \icmlaffiliation{ucsd}{University of California San Diego, La Jolla, CA, USA}
  \icmlaffiliation{princeton}{Princeton University, Princeton, NJ, USA}
  \icmlcorrespondingauthor{Yilang Liu}{\mbox{\href{mailto:yilang.liu@yale.edu}{yilang.liu@yale.edu}}}
  \icmlcorrespondingauthor{Haoxiang~You}{\mbox{\href{mailto:haoxiang.you@yale.edu}{haoxiang.you@yale.edu}}}
  \icmlcorrespondingauthor{Ian~Abraham\nobreak}{\mbox{\href{mailto:ian.abraham@sydney.edu.au}{ian.abraham@sydney.edu.au}}}
  \icmlkeywords{Humanoid parkour, visual policy learning, world models, analytic policy gradients}

  \begin{center}
    \url{https://supervisualmimic.github.io/}
  \end{center}
  \vskip 0.18in
]

\printAffiliationsAndNotice{\raggedright\icmlEqualContribution\enspace}

\begin{abstract}
While recent model-based methods have made learning humanoid whole-body control highly efficient, learning generalist \textit{perceptive} controllers remains computationally expensive and typically relies on multi-stage training pipelines.
We introduce Super Visual Mimic, an efficient model-based learning framework that trains image-conditioned humanoid controllers over challenging terrains in a single stage.
Our approach learns a terrain-aware differentiable world model while jointly optimizing a privileged motion tracker and a visual policy with a shared motor decoder.
On the Perceptive Humanoid Parkour (PHP) benchmark, our method matches the released policy in less than 2 GPU-hours, while a reduced-scale reproduction of PHP reaches 63\% success after 41 GPU-hours.
In 7 hours on a single GPU, Super Visual Mimic learns a generalist perceptive controller that executes a diverse repertoire of highly dynamic whole-body motions.
The learned policy generalizes to unseen terrains and autonomously selects and composes motor skills without a separate motion generator. 
We further deploy our visual policies on a Unitree G1, demonstrating dynamic parkour motions using onboard depth and proprioception.

\end{abstract}

\section{Introduction}
\label{sec:introduction}

Humanoid robots hold the promise of performing a wide range of physical tasks in complex environments designed for humans.
Learning a generalist whole-body controller capable of executing a diverse repertoire of dynamic motions, however, remains computationally expensive~\citep{liao2026beyondmimic,luo2026sonic,shi2026gpc}.
Recent advances in model-based reinforcement learning, notably SuperMimic~\citep{liao2026supermimic}, have dramatically accelerated humanoid motion learning by optimizing policies through a learned differentiable world model.
These advances enable generalist whole-body motion controllers to be trained within hours on a single GPU rather than days on large GPU clusters~\citep{liao2026supermimic,luo2026sonic}.
However, such approaches have primarily focused on proprioceptive control on flat terrain, where the robot does not need to perceive or reason about its surroundings.

\begin{figure*}[t]
  \centering
  \includegraphics[width=\textwidth]{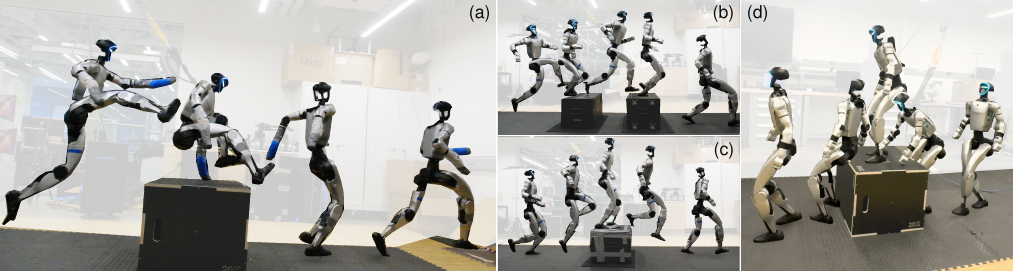}
  \caption{
    \textbf{Parkour on the Unitree G1.}
    Overlaid frames show the robot (a) vaulting a 50.8\,cm box,
    (b) jumping a 40\,cm gap, (c) stepping onto a 38.1\,cm box,
    and (d) climbing a 50.8\,cm box. Motion proceeds left to right in
    (a)--(c) and right to left in (d).
    }
  \label{fig:rollout}
\end{figure*}

Operating in complex environments requires more than the ability to execute diverse motions.
For example, to traverse obstacles up to roughly its own height with parkour-like motions, a humanoid robot must perceive its surroundings and adapt its movements to environmental geometry.
Recent works~\citep{wu2026php, hu2026halo} have demonstrated remarkable visual whole-body control capabilities, enabling humanoids to interact with complex terrain and perform highly dynamic motor skills~\citep{chen2026lightlocoparkour,zhuang2026deepwholebody}.
Despite these advances, learning such visual controllers remains computationally demanding and typically relies on elaborate multi-stage training pipelines~\citep{wu2026php,hu2026halo,chen2026lightlocoparkour}.
These pipelines may involve training multiple privileged motion-tracking experts, distilling their behaviors into a unified visual policy, and further refining the visual policy through reinforcement learning.

In this work, we introduce \textbf{Super Visual Mimic}, a framework for efficiently learning generalist visual whole-body humanoid policies from depth images in a \textit{single} stage.
Rather than sequentially training and distilling privileged experts, we \textit{jointly} learn a privileged motion tracker and a visual policy with a shared motor decoder.
We extend the differentiable world model of SuperMimic with body-centric geometric features of the surrounding terrain, yielding a \textit{terrain-aware} world model that captures robot-terrain interactions.
To enable stable end-to-end visual policy optimization, we decouple visual rendering from policy differentiation while leveraging latent alignment between the motion and visual encoders.

Together, these designs enable Super Visual Mimic to learn a generalist visual whole-body controller for highly dynamic parkour motions in seven hours on a single GPU.
On the benchmark of Perceptive Humanoid Parkour (PHP)~\citep{wu2026php}, our method matches the released policy in less than two GPU-hours, while a reduced-scale reproduction of PHP reaches 63\% success after 41 GPU-hours.
We further show that the learned policy generalizes to unseen terrains and autonomously selects, adapts, and composes motor skills in response to visual observations and user commands, without requiring a separate motion generator.

In summary, our main contributions are as follows:
\begin{itemize}
    \item We introduce Super Visual Mimic, an efficient single-stage model-based framework for training generalist visual whole-body humanoid policies on challenging terrains in hours.
    \item We show that single-stage learning with analytic policy gradients outperforms two-stage distillation and PPO-based alternatives, and study how terrain-aware dynamics, joint training with a privileged tracker, latent alignment, and decoupled depth rendering contribute to policy performance, training efficiency, and stability.
    \item We demonstrate zero-shot transfer of the learned visual policy across multiple physics simulators and to a real humanoid robot, which performs dynamic parkour from onboard depth and proprioception.
\end{itemize}

\section{Related Work}
\label{sec:related_work}

\paragraph{Humanoid Whole-Body Control.}
Learning from human motion has become a prominent paradigm
for acquiring expressive humanoid motor skills, either through
explicit motion tracking~\citep{peng2018deepmimic} or adversarial
motion priors~\citep{peng2021amp,peng2022ase}.
Building on these foundations~\citep{luo2023phc,tessler2024maskedmimic,liao2026beyondmimic},
recent works, including SONIC~\citep{luo2026sonic}, scale motion
tracking to large datasets to obtain generalist
controllers~\citep{he2024omnih2o,chen2025gmt,shi2026gpc}.
HIL~\citep{wang2026hil} and GfR~\citep{wang2026gfr} take a
complementary approach, combining reference-based imitation
with goal-driven learning to enable direct task execution
without reference motions at deployment.
In parallel, vision-based humanoid control from onboard RGB or
depth images has advanced from terrain
locomotion~\citep{zhuang2024humanoidparkour,zhu2026hiking,zhang2026rpl}
to loco-manipulation~\citep{he2026viral,xue2026doorman} and
dynamic whole-body skills and
parkour~\citep{zhuang2026deepwholebody,zhao2026ladderman,hu2026halo}.
Approaches such as PHP~\citep{wu2026php} rely on multi-stage
training with privileged experts and policy distillation,
while others retain reference motions at deployment.
Our approach instead learns a generalist visual whole-body
controller in a single training stage, without policy
distillation or deployment-time reference motions.

\paragraph{Model-Based Policy Learning.}
First-order model-based methods optimize policies by
differentiating returns through a differentiable simulator,
as in SHAC~\citep{xu2022shac} and related methods~\citep{georgiev2024ahac,song2025quadruped},
or through a learned dynamics model~\citep{heess2015svg,hafner2020dreamer,clavera2020maac,georgiev2025pwm}.
Recent works show that differentiating through learned
dynamics substantially accelerates humanoid motion
tracking~\citep{lei2025scalable,liao2026supermimic}.
For visual policy learning, decoupling rendering from the
gradient computation enables efficient policy
optimization~\citep{you2025dva,liu2026sgps}.
Our work builds on these advances, making the learned
dynamics terrain-aware to efficiently train generalist
perceptive humanoid controllers over challenging terrains.
Concurrent work SHADOW~\citep{he2026shadow} also renders depth
in imagined rollouts without differentiating through the
renderer, but distills a privileged teacher before fine-tuning
the student and tracks reference motions at deployment.
Other concurrent works investigate terrain-aware world
models~\citep{xing2026dynamimic,heyrman2026tgi}
and exact simulator gradients for humanoid
tracking~\citep{lu2026nablamimic}; we discuss these and
other related works further in \cref{app:related_work}.

\section{Problem Formulation and Preliminaries}
\label{sec:formulation}

\subsection{Problem Formulation}
\label{sec:formulation:problem}

We consider a humanoid robot on terrain with geometry $\mathcal{T}$.
The state $s_t$ comprises the root pose and velocity and the joint
positions and velocities.
The action $a_t \in \R^{29}$ specifies joint position targets.
The dynamics are
\begin{equation}
  \label{eq:dynamics}
  s_{t+1} = F(s_t, a_t, \simctx, \mathcal{T}),
\end{equation}
where $\simctx$ is a randomized simulation context.

At deployment, the policy observes $o_t = (I_t, c_t, h_t)$: a depth
image $I_t = \render(s_t)$ rendered on the terrain $\mathcal{T}$, a
directional command $c_t$, and a proprioceptive history $h_t$.
During training, the reference motion $g_t$, the state $s_t$, the
context $\simctx$, and the terrain $\mathcal{T}$ are also available.

We seek a policy $\policy(a_t \mid o_t)$ that maximizes the expected
tracking return
\begin{equation}
  \label{eq:tracking_objective}
  \max_{\theta}\;
  \E\Big[\sum_{t} \gamma^{t}\, r(s_{t+1}, a_t)\Big],
\end{equation}
where the reward $r$ \citep{liao2026beyondmimic} measures agreement
with a reference motion that the policy never observes.
The policy is trained from scratch in a single stage.
\Cref{app:setting} details the task setting.

\subsection{Preliminaries: SuperMimic}
\label{sec:formulation:prelim}

SuperMimic \citep{liao2026supermimic} fits a differentiable world
model $\wm(s_t, a_t, \simctx)$ to simulated transitions and optimizes
the policy with first-order gradients of the return over imagined
rollouts.
The policy is an encoder of the reference, $z_t = E_\theta(g_t)$,
followed by a motor decoder, $a_t = D_\theta(z_t, h_t)$.
It addresses flat terrain with $o_t = (g_t, h_t)$.
A velocity interface replaces $g_t$ with a velocity command through a
separate encoder, whose training does not update the shared decoder.
\section{Method}
\label{sec:method}
\begin{figure*}[t]
    \centering
    \includegraphics[width=\textwidth]{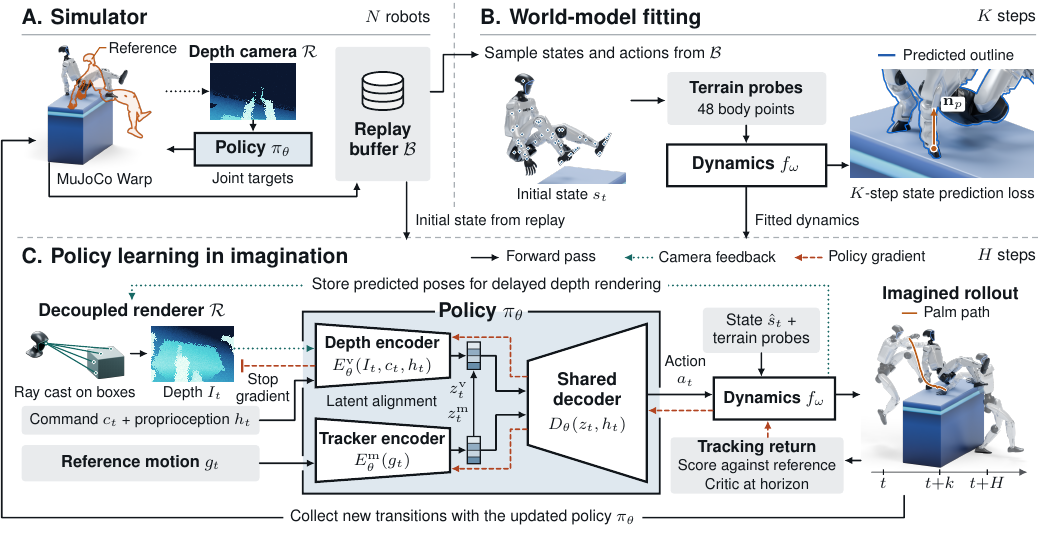}
    \caption{
        \textbf{Overview of Super Visual Mimic.}
        \textbf{A. Data collection.} The motion
        tracker and visual policy act in parallel
        simulated environments through a shared
        motor decoder.
        \textbf{B. World model learning.} A
        terrain-aware differentiable world model is
        fitted to the collected transitions.
        \textbf{C. Joint policy optimization.} Both
        policies are optimized on imagined rollouts;
        depth is rendered from imagined states, and
        policy gradients propagate through the
        learned dynamics but not the renderer.
    }
    \label{fig:overview}
\end{figure*}

SuperMimic trains only on flat ground and without vision.
Extending it to perceptive control over terrain raises three
challenges.
\emph{(1) Terrain-dependent dynamics.}
Over obstacles, the next state depends on the geometry near each
body part, which $\wm(s_t, a_t, \simctx)$ does not observe.
We therefore condition the world model on body-centric terrain
features, recomputed at every predicted state
(\cref{sec:method:worldmodel}).
\emph{(2) Selecting motions from vision.}
Without a reference motion, the policy must infer from depth and a
coarse command which motion suits the terrain.
We train it jointly with a privileged motion tracker. The visual
policy never observes the reference, which instead guides it through
the tracking reward and latent alignment. Unlike the velocity
interface of SuperMimic, our visual policy also updates the shared
motor decoder (\cref{sec:method:training}).
\emph{(3) Costly visual rollouts.}
Every imagined state requires a new depth image, and
differentiating through rendering is expensive.
We render depth at every step but do not backpropagate through the
renderer (\cref{sec:method:training}).

\Cref{fig:overview} illustrates the overall training framework,
a single loop that repeatedly collects transitions in simulation,
fits a terrain-aware differentiable world model, and
optimizes both policies through imagined rollouts.

\subsection{Motion and Terrain Generation}
\label{sec:method:data}

Unlike common locomotion behaviors such as walking and running,
highly dynamic and contact-rich parkour motions are difficult to
capture, so the available motion-capture data contains only a few
short clips for each skill.
To generate diverse reference trajectories, we adopt the
motion matching framework of PHP \citep{wu2026php}, which
takes a sequence of locomotion commands and parkour skills
and composes the corresponding motion clips into continuous
trajectories. During this process, the associated obstacles
are positioned according to the generated motions, and
directional commands are recorded at each timestep.

We extend this framework to generate more diverse skill
compositions, chaining multiple obstacles in a single
trajectory and covering a broader range of complex whole-body
behaviors. Following PHP, the terrain geometry of each
reference trajectory is further randomized, in obstacle
widths or surrounding obstacles, while preserving
compatibility with the reference motion.
The resulting motion, terrain geometry, and directional
commands $c_t$ are used for policy learning.
Further details are provided in \cref{app:data}.

\subsection{Terrain-Aware Differentiable World Model}
\label{sec:method:worldmodel}

To account for robot--terrain interactions, we extend the
differentiable world model of SuperMimic
\citep{liao2026supermimic} by conditioning it on a local
terrain representation $\terrain(s_t)$ in addition to the
robot state, action, and simulation context:
\begin{equation}
    \label{eq:worldmodel}
    \hat{s}_{t+1} =
    \wm\big(\hat{s}_t, a_t, \simctx, \terrain(\hat{s}_t)\big).
\end{equation}

\paragraph{Body-centric terrain representation.}
Prior work such as PHP \citep{wu2026php} represents
terrain with a height map sampled on a grid around the
robot's root. However, predicting contact-rich whole-body
dynamics depends on the spatial relationship
between body parts and nearby terrain surfaces.
A height map neither explicitly captures this relationship
nor adequately represents vertical surfaces.

\begin{figure}[h]
    \centering
    \includegraphics[width=\columnwidth]{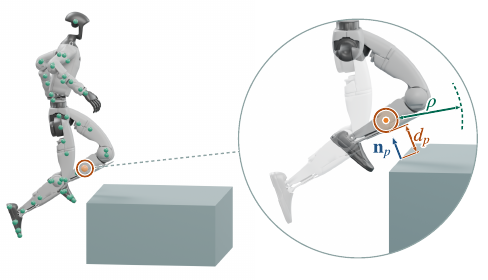}
    \caption{
        \textbf{Body-centric terrain representation.}
        Probes distributed over the robot's collision geometry
        characterize nearby terrain through signed distances
        and surface normals.
    }
    \label{fig:terrain_probes}
\end{figure}

We instead represent the terrain relative to the robot's
collision geometry. As illustrated in
\cref{fig:terrain_probes}, we distribute $P=48$ probes
at the centers of collision spheres and the endpoints
of collision capsules.
At each probe, we compute the signed distance $d_p$
from the robot's collision surface
to the nearest terrain surface and the unit normal $n_p$,
which points from the closest terrain point toward the
probe. We construct a four-dimensional feature vector:
\begin{equation}
    \begin{aligned}
        c_p &= \operatorname{clip}(d_p/\rho, -1, 1), \\
        \mathbf{f}_p &=
        \left[c_p,\;
        \operatorname{clip}(1-c_p,0,1) R(s)^\top n_p\right],
    \end{aligned}
\end{equation}
where $\rho=0.25$\,m is the distance threshold and
$R(s)$ is the root rotation matrix.
The surface normal is expressed in the robot's root
frame and attenuated with distance to exclude the
influence of distant terrain.

We concatenate the features from all probes to obtain
the terrain representation
$\terrain(s)=[\mathbf{f}_1,\ldots,\mathbf{f}_P]$.
The resulting $4P$-dimensional representation is provided
to the world model and the privileged critic, but not to
the visual policy, which perceives the terrain exclusively
through depth images.

\paragraph{World model learning.}
Given the known terrain geometry, the terrain features can
be directly computed from any robot state through forward
kinematics and geometric queries.
Rather than learning to predict the terrain features,
the world model only predicts the evolution of the robot
state, from which the terrain features are recomputed at
each imagined step.
Following SuperMimic, we train the world model on transitions
collected in simulation using a multi-step autoregressive
prediction objective:
\begin{equation}
    \label{eq:worldmodel_loss}
    \mathcal{L}_{\mathrm{WM}}(\omega)
    =
    \mathbb{E}_{\mathcal{B}}
    \left[
        \sum_{k=1}^{K}
        \ell(\hat{s}_{t+k}, s_{t+k})
    \right],
\end{equation}
where $\mathcal{B}$ denotes the replay buffer, $K$ is the
prediction horizon, and $\ell$ is the state prediction loss.

\subsection{Joint Policy Optimization}
\label{sec:method:training}

\paragraph{Policy architecture.}
Following the encoder--decoder architecture of SuperMimic,
we parameterize the privileged motion tracker and the visual
policy with separate encoders and a shared motor decoder
$D_\theta$:
\begin{equation}
  \label{eq:policy}
  \begin{aligned}
    z^{\mathrm{m}}_t &= \tanh\!\big(E^{\mathrm{m}}_\theta(g_t)\big), \\
    z^{\mathrm{v}}_t &= \tanh\!\big(E^{\mathrm{v}}_\theta(I_t, c_t, h_t)\big), \\
    a_t &= D_\theta(z_t, h_t),
  \end{aligned}
\end{equation}
where $z_t$ is the latent produced by the policy controlling
the robot. The motion tracker encodes the upcoming reference
motion, whereas the visual policy encodes only onboard
observations and commands. With a shared motor decoder,
both policies express motor skills in a common latent space.

\paragraph{Decoupled depth rendering.}
To optimize the visual policy through imagined rollouts,
we render depth images at each imagined state via ray
casting, with the camera pose determined by forward
kinematics. The same renderer $\render$ is used for both
data collection and imagined rollouts.

Differentiating through rendering incurs substantial
computational and memory overhead.
However, \citet{you2025dva} demonstrate that decoupling
rendering from policy differentiation can substantially
reduce this overhead without compromising learning
performance. We therefore treat rendered depth images
as stop-gradient inputs:
\begin{equation}
  \label{eq:render}
  I_t = \sg\big(\render(\hat s_t)\big).
\end{equation}
Depth images are thus updated at every imagined
state, while policy gradients propagate through the
learned dynamics and proprioceptive observations
but not the renderer.

\paragraph{Training objective.}
At each iteration, half of the simulated robots are
controlled by the motion tracker and the other half by
the visual policy. We collect experience with both policies to train a shared world model
(\cref{fig:overview}A,\,B).
For policy optimization, we sample initial states from
the replay buffer and perform $H$-step imagined rollouts,
again distributed equally between the two policies
(\cref{fig:overview}C).
Since only the visual policy requires depth observations,
joint training halves the number of states to render
during both data collection and imagined rollouts.
We train both policies to maximize the expected imagined tracking
return:
\begin{equation}
  \label{eq:objective}
  J(\theta) = \E\Big[\sum_{t=0}^{H-1} \gamma^{t} S_t\,
    r(\hat s_{t+1}, a_t) + \gamma^{H} S_H\, \critic(\hat s_H)\Big],
\end{equation}
where $r$ is the motion tracking reward
\citep{liao2026beyondmimic}, $S_t$ is the probability of
survival up to step $t$, and $\critic$ is a shared
privileged critic. The reference motion provides a
learning signal for both policies through the tracking
reward, without being exposed to the visual policy.

\paragraph{Latent alignment.}
Following the latent alignment scheme in
SuperMimic \citep{liao2026supermimic}, we regularize
the visual latent toward the corresponding motion latent:
\begin{equation}
  \label{eq:latent}
  \mathcal{L}_{\mathrm{align}} = \beta \sum_{t=0}^{H-1}
    \tfrac{1}{d}\,\big\| z^{\mathrm{v}}_t -
    \sg\big(z^{\mathrm{m}}_t\big) \big\|^2,
\end{equation}
where $d$ is the latent dimension, and $\beta$ is the regularization weight.
This auxiliary loss is applied only to imagined rollouts
under the visual policy and updates only the visual encoder.
Empirically, we find that latent alignment improves
training stability, particularly by mitigating performance
degradation in the later stages of training.
The overall policy objective is
$J(\theta) - \mathcal{L}_{\mathrm{align}}$.
\Cref{alg:training} summarizes the full training procedure.

\subsection{Additional Details}
\label{sec:method:practical}

\paragraph{Deployment considerations.}
To improve robustness to realistic depth observations,
we render both the surrounding terrain and the robot's
own body, and incorporate sensor noise, camera pose
perturbations, and an observation latency of 3--4 control
steps. These effects are modeled consistently during
data collection and imagined rollouts, with delayed
depth images rendered from the corresponding earlier
states.
At deployment, only the visual encoder and motor decoder
are used, without requiring reference motions or a separate
motion generator.
\section{Experiments}
\label{sec:experiments}

We evaluate Super Visual Mimic from three perspectives:
(i) training efficiency compared with existing methods and
alternative learning paradigms,
(ii) the effect of individual design choices on visual
policy learning, and
(iii) the generalization and capabilities of the learned
controller.

\subsection{Experimental Setup}
\label{sec:exp:setup}

\paragraph{Training setup.}
We conduct all training in MuJoCo Warp
\citep{todorov2012mujoco,mujocowarp} using mjlab
\citep{zakka2026mjlab}.
Unless otherwise specified, each training run uses
4,096 parallel environments on a single NVIDIA RTX PRO
6000 Blackwell GPU.
We report wall-clock training time, excluding policy
evaluation.

\paragraph{Motion datasets.}
Our main benchmark covers 16 types of obstacle traversal
skills, including stepping, climbing, hurdling, vaulting,
jumping, and rolling, as well as locomotion and
multi-obstacle courses.
The dataset consists of 1,322 training clips (5.5 hours),
and we evaluate on 185 held-out clips that involve
obstacle traversal.

\paragraph{Evaluation protocol.}
We evaluate the learned visual policy on held-out motion
clips with unseen terrain variants, without providing
reference motions to the policy.
A trial is successful if the robot traverses all obstacles
and finishes on its feet.
We report the number of successful trials out of 185 on
our main benchmark and 40 on the \php{} benchmark.
Unless otherwise specified, we report means over three
random seeds. Shaded regions or vertical bars in figures
and brackets in tables indicate the min--max range.
Additional training and evaluation details are provided
in the appendix.
\subsection{Training Efficiency}
\label{sec:exp:efficiency}

\begin{figure}[t]
    \centering
    \includegraphics[width=\columnwidth]{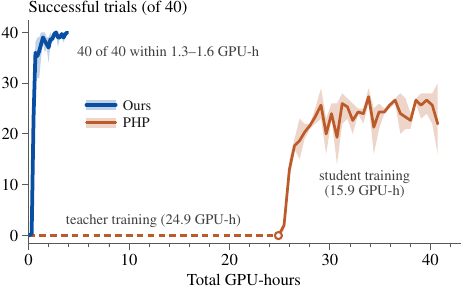}
    \caption{
        \textbf{Training efficiency on \php's
        benchmark.}
        Performance versus total GPU-hours,
        including teacher training for \php{}
        (our reduced-scale reproduction).
    }
    \label{fig:php}
\end{figure}

\paragraph{Comparison with \php.}
We first compare our method with \php{} \citep{wu2026php}
on its five publicly available motion datasets.
\ifdefined\ispreprint
We evaluate both policies on 20 held-out obstacle
clips, each on two unseen terrain variants.
\fi
As shown in \cref{fig:php}, our method first completes all
40 trials after 1.3--1.6 GPU-hours, matching the released
\php{} policy.

We reproduce \php{} on the same hardware using the default
settings of its smaller-scale mjlab port \citep{parkourmjlab},
with at most 2{,}048 parallel environments instead of the
original 16{,}384.
\ifdefined\ispreprint
We train one teacher per motion dataset and then distill
the five teachers into a single visual policy.
\fi
Mean training time is 40.7 GPU-hours\ifdefined\ispreprint,
including 24.9 GPU-hours for the teachers\fi.
Over the last five checkpoints of three seeds, it averages
25.3 successful trials out of 40, compared with 39.5 for our
method. As the released policy shows, \php{} performs better
at full scale (\cref{app:php}).

\begin{figure}[t]
    \centering
    \includegraphics[width=\columnwidth]{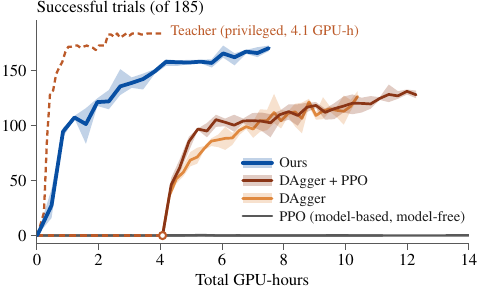}
    \caption{
        \textbf{Comparison across learning
        paradigms.}
        Performance on the main benchmark versus
        total training time on a single GPU,
        including teacher training for two-stage
        approaches.
    }
    \label{fig:learning_paradigms}
\end{figure}

\paragraph{Comparison across learning paradigms.}
We compare our method with alternative learning paradigms
under a common experimental setup.
For two-stage approaches, we first train a privileged
motion tracker and subsequently train a visual policy
using either DAgger \citep{ross2011dagger} alone or
a combination of DAgger and PPO \citep{schulman2017ppo},
following the teacher--student training paradigm of
existing perceptive humanoid controllers.
For single-stage approaches, we consider both
model-based PPO, which optimizes the visual policy
using imagined rollouts in the learned world model,
and model-free PPO, which learns directly from
interactions with the simulator.
All approaches share the same motion dataset,
visual policy architecture, and evaluation protocol.

As shown in \cref{fig:learning_paradigms}, our method
consistently outperforms the two-stage approaches
throughout training.
It completes 166.7 of 185 trials in 7.6 GPU-hours,
whereas both two-stage approaches remain below 130 after
more than 10 GPU-hours.
Neither single-stage PPO baseline learns to reliably
traverse obstacles within its training budget.
These results demonstrate the advantages of combining
single-stage learning with analytic policy gradients
for efficient perceptive humanoid control.

\begin{figure}[t]
    \centering
    \includegraphics[width=\columnwidth]{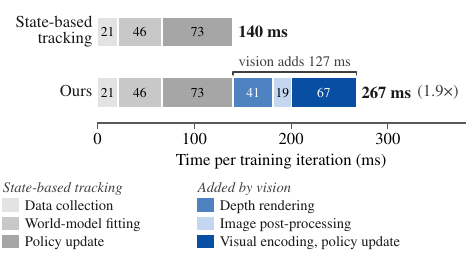}
    \caption{
        \textbf{Computational cost of visual policy
        learning.}
        Time per iteration for state-based motion tracking
        (gray) and the additional cost of vision (blue).
    }
    \label{fig:cost}
\end{figure}

\begin{table}[t]
    \centering
    \caption{
        \textbf{Ablation of terrain
        representations.}
        Successful trials on the main benchmark (out of 185) and
        open-loop root position error of the world
        model after 8 steps, without and with
        obstacle contact.
        Values are means over three seeds; brackets
        give the min--max range of the successful trials.
    }
    \label{tab:terrain_ablation}
    \small
    \setlength{\tabcolsep}{3pt}
    \resizebox{\columnwidth}{!}{%
    \begin{tabular}{@{}lccc@{}}
        \toprule
        & & \multicolumn{2}{c}{Model error (cm) $\downarrow$} \\
        \cmidrule(l){3-4}
        Terrain representation & Successes $\uparrow$
        & No contact & Contact \\
        \midrule
        Body-centric probes (ours) & \textbf{166.7}\,{\scriptsize[164.4,\,167.9]} & 0.21 & 0.37 \\
        Height map in the critic & 163.4\,{\scriptsize[162.1,\,165.8]} & 0.20 & 0.35 \\
        Height map in the world model & 155.8\,{\scriptsize[154.1,\,157.2]} & 0.26 & 0.58 \\
        No terrain in the world model & 67.0\,{\scriptsize[61.8,\,69.9]} & 0.30 & 1.10 \\
        \bottomrule
    \end{tabular}%
    }
\end{table}

\paragraph{Computational cost.}
As shown in \cref{fig:cost}, adding vision to state-based
motion tracking increases the time per iteration from
140 to 267\,ms ($1.9\times$).
\ifdefined\ispreprint
Of the additional 127\,ms, 88\% is spent on the policy
update. At each step of an imagined rollout, we render,
process, and encode a depth image.
The time spent fitting the world model remains unchanged.
We report the cost of each component in \cref{app:profiling}.
\else
Most of the increase occurs during the policy update
(\cref{app:profiling}).
\fi

\subsection{Ablation Studies}
\label{sec:exp:ablation}

\paragraph{Terrain representation.}
We investigate the importance of terrain information
and the effectiveness of our body-centric probes by
replacing them with a conventional height map in
either the critic or the world model, and by removing
terrain information from the world model altogether.
For each variant, we also measure the prediction error
of its world model (\cref{app:worldmodel}).
As shown in \cref{tab:terrain_ablation}, the terrain
representation matters most in the world model.
A height map in the critic leaves the model error
unchanged and the number of successful trials within the
variation across seeds.
A height map in the world model increases the prediction
error in contact by $1.6\times$ and lowers the
number of successful trials.
Without terrain information, the error in contact
triples and the policy fails on most of the benchmark.
Body-centric probes are thus particularly beneficial
for modeling robot--terrain interactions.

\begin{figure}[t]
    \centering
    \includegraphics[width=\columnwidth]{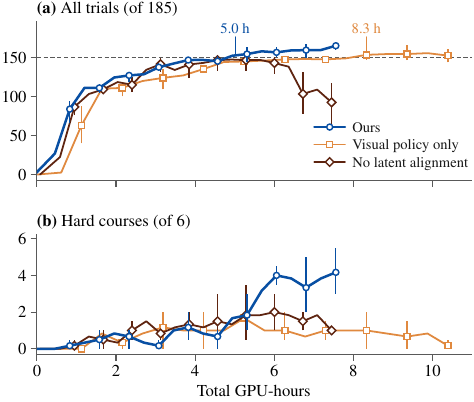}
    \caption{
        \textbf{Effect of joint policy training.}
        Successful trials versus total GPU-hours on
        (a) the main benchmark and (b) six of its
        hardest held-out courses, each chaining a
        35\,cm jump with another obstacle such as a
        vault, a hurdle, or the 1.34\,m wall.
        Our method completes about four of the six by
        the end of training, whereas neither ablation
        averages more than two at any point.
        Times in (a) indicate when the mean first
        reaches 150 successful trials.
    }
    \label{fig:joint_training}
\end{figure}

\paragraph{Effect of joint policy training.}
We jointly train a privileged motion tracker and the
visual policy with a shared motor decoder
(\cref{sec:method:training}), and ablate it in two ways.

\emph{Visual policy only.}
We remove the motion tracker, so that the visual policy
controls all robots and imagined rollouts and trains
the motor decoder by itself.
As shown in \cref{fig:joint_training}, the visual
policy alone still learns most obstacle traversal
skills.
However, joint training reaches 150 successful trials
about $1.7\times$ faster, since rollouts of the motion
tracker require no depth rendering.
It also helps acquire the hardest skill, the
high roll: by the end of training, all three seeds
succeed on at least 15 of the 19 trials containing a
high roll with joint training, whereas without the
tracker one seed succeeds on 15 and the other two on
none.

\emph{No latent alignment.}
We keep the motion tracker but remove the latent
alignment loss in \cref{eq:latent}.
As shown in \cref{fig:joint_training}, this has little
effect early in training, but performance deteriorates
later in all three seeds.
This suggests that aligning the two encoders helps
stabilize joint training with a shared motor decoder.

\begin{figure}[t]
    \centering
    \includegraphics[width=\columnwidth]{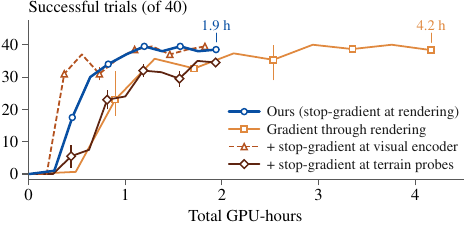}
    \caption{
        \textbf{Effect of stop-gradient operations.}
        Successful trials on the \php{} benchmark
        versus total GPU-hours with every variant
        trained for 25{,}000 iterations.
        Backpropagating through rendering more than
        doubles the training time per iteration.
    }
    \label{fig:stop_gradient}
\end{figure}

\begin{figure*}[!t]
    \centering
    \includegraphics[width=\textwidth]{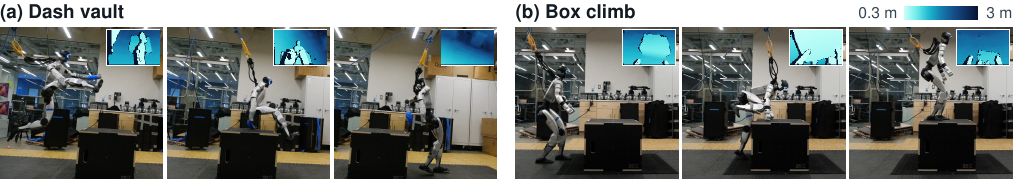}
    \caption{\textbf{Hardware demonstrations on the Unitree G1.} Our visual policies enable the robot to (a) vault over and (b) climb onto a 50.8\,cm box. Each inset shows the corresponding onboard depth observation.}
    \label{fig:hardware_depth}
\end{figure*}

\begin{figure}[t]
    \centering
    \includegraphics[width=\columnwidth]{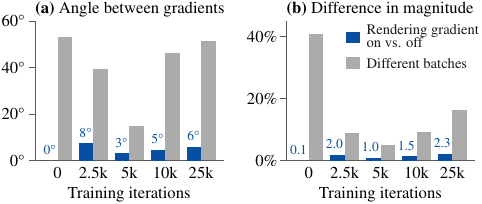}
    \caption{
        \textbf{Effect of differentiating through depth
        rendering on the policy gradient.}
        Difference in (a) direction and (b) magnitude
        between the policy gradients computed with and
        without the gradient through depth rendering on the
        same batch (blue), and between those computed on
        different batches of initial states (gray), at five
        training checkpoints.
    }
    \label{fig:gradient_similarity}
\end{figure}

\paragraph{Effect of stop-gradient operations.}
Our method stops gradients at the rendered depth images
(\cref{eq:render}), so that the policy gradient does not
propagate through depth rendering.
We compare it with a variant that differentiates through
depth rendering, and with two variants that additionally
stop the policy gradient at the output of the visual
encoder, which latent alignment already supervises, or
at the body-centric probes, which, like depth rendering,
are non-smooth geometric queries of the terrain.

As shown in \cref{fig:stop_gradient}, differentiating
through depth rendering leaves the learning curve per
iteration almost unchanged, whereas stopping these
gradients makes each training iteration $2.2\times$
faster (1.9 versus 4.2 GPU-hours per run).
Neither additional stop-gradient operation improves
training further.
Stopping gradients at the visual encoder achieves
comparable performance without a noticeable speed-up,
since the alignment loss still backpropagates through
the encoder, and stopping them at the body-centric
probes slows down learning and lowers the final
performance.

To further understand why depth rendering can be
decoupled, we compare the policy gradients computed
with and without differentiating through depth
rendering on the same imagined rollouts.
As shown in \cref{fig:gradient_similarity}, they
are nearly identical: the angle between them
stays below 8$^\circ$ and their magnitudes differ by at
most 2.3\%, far less than for two gradients computed
from different batches of initial states.
This suggests that the gradient contribution through
depth observations is largely redundant in our
setting.

\paragraph{Muon vs.\ Adam.}
Following recent model-based motion trackers
\citep{dao2026instanttrack,chen2026blinkmimic}, we adopt
Muon \citep{jordan2024muon} for all MLPs.
Compared with a variant that uses Adam for all parameters,
Muon reaches comparable imagined rewards in
$1.6$--$2.2\times$ fewer training iterations at a
negligible increase in iteration time
(\cref{app:optimizer}).

\subsection{Generalization and Policy Capabilities}
\label{sec:exp:capabilities}

\paragraph{Unseen terrain and courses.}
Training randomizes only obstacle widths and the boxes
beside the path. We therefore move or resize every obstacle
in the 185 held-out clips without changing the commands.
With obstacles moved by 40\,cm along the path, the policy
completes 140--145 trials (167 when unmoved), whereas the
state-based tracker, which follows the reference, drops
from 183 to at most 20.
With obstacles 20\% taller, the policy completes only 88.
On new courses, it completes 82\% of those with obstacle
pairs unseen in training and 58\% of those with four or five
obstacles, compared with 75\% of courses generated as in
training (\cref{app:generalization}).

\paragraph{Command following.}
As shown in \cref{fig:command_following}, the policy,
trained without an explicit velocity-tracking reward,
switches from walking to running or changes direction
in response to a user command.
Steady-state speed errors are about 5\%.
The median response time is about 0.85\,s, comparable
to that of the reference motions (\cref{app:commands}).

\begin{table}[t]
    \centering
    \caption{
        \textbf{Cross-simulator evaluation.}
        Successful trials of the same exported
        policy on all held-out clips,
        single-obstacle clips, and multi-obstacle
        courses.
        Transfer results are averaged over three repeats.
    }
    \label{tab:cross_sim_main}
    \small
    \setlength{\tabcolsep}{3pt}
    \begin{tabular}{@{}lccc@{}}
        \toprule
        & \multicolumn{3}{c}{Successful trials} \\
        \cmidrule(l){2-4}
        Simulator & All (185) & Single (83) & Courses (102) \\
        \midrule
        MuJoCo Warp (training) & 173 & 83 & 90 \\
        \midrule
        MuJoCo C & 165.7 & 80.3 & 85.3 \\
        Genesis & 157.3 & 80.0 & 77.3 \\
        Isaac Sim & 138.3 & 72.3 & 66.0 \\
        \bottomrule
    \end{tabular}
\end{table}

\paragraph{Cross-simulator transfer.}
We run the policy of the best-performing seed without
fine-tuning in MuJoCo
\citep{todorov2012mujoco}, Genesis \citep{genesis},
and Isaac Sim \citep{isaacsim} (\cref{app:cross_sim}).
As shown in \cref{tab:cross_sim_main}, the policy
transfers zero-shot to all three.

\paragraph{Hardware demonstrations.}
\label{sec:hardware_demos}
We deploy our visual policies zero-shot on a Unitree G1
(\cref{fig:rollout}).
Using onboard depth and proprioception, the robot vaults
over and climbs onto the same 50.8\,cm box
(\cref{fig:hardware_depth}, \cref{app:hardware}).

\section{Conclusion}
\label{sec:conclusion}

We presented Super Visual Mimic, a model-based framework that learns generalist perceptive humanoid controllers in a single stage, in hours on one GPU.
It combines a terrain-aware differentiable world model, joint training of a privileged tracker and a visual policy with a shared decoder, and depth rendering decoupled from policy differentiation.
The policy generalizes to unseen terrains, follows user commands without a separate motion generator, and transfers zero-shot to other simulators and a real humanoid robot.


\section*{AI Disclosure Statement}

We used large language models (Claude and GPT) to assist with code
development, the preparation of figures, and the drafting and revision of the
manuscript text.
All AI-assisted code and text were reviewed and verified by the authors, who
take full responsibility for the content of this paper.

\section*{Impact Statement}

This paper presents work whose goal is to advance the field of machine
learning. There are many potential societal consequences of our work, none of
which we feel must be specifically highlighted here.

\bibliography{references}
\bibliographystyle{icml2027}

\newpage
\appendix
\onecolumn

\section{Extended Related Work}
\label{app:related_work}

\subsection{Humanoid Motion Control from Human Motion}

DeepMimic~\citep{peng2018deepmimic} learns motor skills through
explicit motion tracking, while AMP~\citep{peng2021amp},
ASE~\citep{peng2022ase}, and CALM~\citep{tessler2023calm} develop
adversarial motion priors and reusable latent skill spaces.
These approaches have been extended to legged
robots~\citep{peng2020imitatinganimals,escontrela2022amploco},
scene interaction and terrain
traversal~\citep{hassan2023interphys,rempe2023tracepace,xu2025parc},
learned tracking objectives~\citep{zhang2025add},
motion diffusion~\citep{tevet2025closd}, and partial-goal
conditioning~\citep{tessler2024maskedmimic}.
Recent works reproduce highly dynamic motions on real
humanoids~\citep{he2025asap,xie2025kungfubot,liao2026beyondmimic,sleiman2026zest},
supported by interaction-preserving motion
retargeting~\citep{yang2025omniretarget}.
Generalist controllers are obtained either by distilling
privileged teachers or motion
specialists~\citep{luo2023phc,he2024omnih2o,ji2024exbody2,he2025hover,wang2026omnixtreme}
or by directly training a single
tracker~\citep{chen2025gmt,ze2025twist,luo2026sonic}.
Related efforts explore large-scale generative
pretraining~\citep{shi2026gpc} and promptable behavior
foundation models~\citep{tirinzoni2025metamotivo,zeng2025bfm,li2026bfmzero,tessler2026metatron}.
Training efficiency has improved through massively parallel
simulation~\citep{rudin2021minutes}, off-policy
learning~\citep{seo2025fasttd3,seo2025fastsac}, and first-order
policy optimization.

Beyond tracking reference motions, HIL~\citep{wang2026hil}
and GfR~\citep{wang2026gfr} combine reference-based imitation
with goal-driven learning to obtain policies that do not
require reference motions at deployment.
Reusable motor skills can also be obtained through latent
skill distillation~\citep{merel2019npmp,yao2022controlvae,luo2024pulse}
or joint training and alignment of multiple goal
encoders~\citep{yin2025unitracker,luo2026sonic}.
Our architecture follows the shared-decoder design of
SuperMimic~\citep{liao2026supermimic}, extending it with a
depth encoder trained jointly with the privileged tracker
using the tracking objective of
BeyondMimic~\citep{liao2026beyondmimic}.

\subsection{Perceptive Legged and Humanoid Control}

Perceptive locomotion commonly relies on distilling privileged
terrain information into policies that use onboard
sensing~\citep{miki2022perceptive,agarwal2022egocentric,zhuang2023robotparkour,cheng2024extremeparkour,rudin2026parkourwild},
with hierarchical~\citep{hoeller2024anymalparkour} and
single-stage~\citep{luo2024pie} alternatives.
Humanoid locomotion policies have been trained using elevation
maps or LiDAR~\citep{long2025pim,wang2025beamdojo,ben2025gallant,he2025ame,heyrman2026watchyourstep}
and depth images~\citep{zhuang2024humanoidparkour,zhu2026hiking,zhang2026rpl,hao2026cref,chen2026cap,liu2026wmloco,yang2026long}.
Several methods directly train depth-based
policies~\citep{zhu2026hiking,hao2026cref,liu2026wmloco,yang2026long},
while others jointly train teachers and
students~\citep{fu2022roa,wang2024cts,wu2025l2t,song2025successive}.

For more complex whole-body skills, multi-stage training
remains a common approach.
VideoMimic~\citep{allshire2025videomimic} distills motion
trackers into height-map policies, while PHP~\citep{wu2026php}
distills privileged motion-tracking experts into a
depth-based student using DAgger, followed by reinforcement
learning.
Related pipelines address multi-skill parkour, high platforms,
ladders, and other challenging
terrain~\citep{chen2026lightlocoparkour,wang2026apex,zhao2026ladderman,sun2026terrainindexed,he2026acp},
as well as vision-based humanoid
loco-manipulation~\citep{he2026viral,xue2026doorman}.
Other approaches retain motion conditioning at deployment
through perceptive
trackers~\citep{zhuang2026deepwholebody,krishna2026vibe,wang2026perceptivebfm,wang2026pbfm,bohlinger2026forgetmenot},
terrain adapters~\citep{li2026pgmt,li2026graft,zhuang2026perceptivesonic},
or motion generators~\citep{olkin2026generatetrackimprove,hu2026halo}.
Concurrent work~\citep{wang2026afp} directly trains a depth-based
parkour policy with adversarial motion and force priors using
force-annotated reference data.
Our method shares the reference-free deployment interface of
PHP but jointly trains the privileged tracker and visual
policy through a learned world model, without a separate
distillation stage.

\subsection{Model-Based Policy Learning}

First-order methods optimize policies using analytic gradients
through differentiable simulators~\citep{xu2022shac,georgiev2024ahac,xing2025sapo}
or learned dynamics~\citep{heess2015svg,hafner2020dreamer,clavera2020maac,georgiev2025pwm}.
Despite challenges associated with differentiating through
contact~\citep{metz2021gradients,suh2022differentiable,paulus2026diffmjx,onoda2026does},
simulator gradients have been applied to character motion
tracking~\citep{ren2023diffmimic}, quadruped
control~\citep{song2025quadruped,schwarke2025deployable},
and humanoid control~\citep{aditya2026bundled,lu2026nablamimic}.
Differentiating through learned dynamics has similarly enabled
character animation~\citep{fussell2021supertrack,yao2022controlvae},
quadruped control~\citep{shi2024efficient,amigo2025dmo},
and efficient humanoid motion
tracking~\citep{lei2025scalable,liao2026supermimic}.
Recent works further investigate training
efficiency~\citep{dao2026instanttrack,dao2026physicsaware,chen2026blinkmimic,bohlinger2026xmimic},
gradient conditioning~\citep{dang2026trustwhatrepeats,yu2026taming},
real-robot dynamics~\citep{chen2026humanoidndm}, and
vision-language-action models~\citep{wu2026diffgr00t}.

Beyond first-order optimization, learned dynamics have been
used for imagined policy
updates~\citep{janner2019mbpo,wu2022daydreamer,hafner2025dreamerv3,li2025rwm,li2025rwmu},
planning~\citep{hansen2024tdmpc2,hansen2025puppeteer,roth2025perceptivefdm,liu2026egovcp},
and state estimation or
perception~\citep{gu2024dwl,lai2025wmp,liu2026wmloco}.
Neural Robot Dynamics~\citep{xu2025nerd} and
FlashNeRD~\citep{ataei2026flashnerd} condition neural
simulators on contact distances and normals,
alongside related neural and semi-structured simulation
approaches~\citep{levy2024ssrl,son2026palettesim}.
Recent differentiable world models incorporate terrain
geometry through foot heights~\citep{bohlinger2026xmimic},
local height maps~\citep{xing2026dynamimic}, vertical
clearances and height grids~\citep{he2026shadow}, and
distance and surface-normal features~\citep{heyrman2026tgi}.
Our world model adopts a related geometric representation,
querying terrain distances and normals at body-attached
probes during imagined rollouts.

For visual policy learning, differentiating through image
formation incurs substantial computational
cost~\citep{jatavallabhula2021gradsim}.
D.Va~\citep{you2025dva} decouples rendering from policy
gradients, with related designs explored in subsequent
works~\citep{luo2025residual,you2026sdpg,liu2026sgps}.
Analytic gradients have also been applied to visual
flight~\citep{zhang2025backtonewton,heeg2025quadrotor},
teacher--student depth control~\citep{fan2026e2drl}, and
generative world models with detached image
generation~\citep{amigo2026coupled}.
Concurrent work SHADOW~\citep{he2026shadow} also renders depth
at the imagined states of a terrain-aware world model without
differentiating through rendering.
It distills a privileged height-map teacher into a depth-based
student using DAgger before fine-tuning the student through the
world model, and its deployed policy tracks flat-ground
reference motions over terrain.
Our method applies the same decoupling but jointly trains the
privileged tracker and depth-based policy from scratch, without
a separate distillation stage or reference motions at deployment.

\section{Implementation Details}
\label{app:implementation}

This section describes the task setting (\cref{app:setting}), the generation
of reference trajectories (\cref{app:data}), the training procedure
(\cref{app:training}), and the hyperparameters of our method
(\cref{app:hyperparameters}).

\subsection{Task Setting}
\label{app:setting}

\paragraph{Robot and observations.}
We control a Unitree G1 humanoid with 29 actuated joints at 50\,Hz. The action
$a_t \in \R^{29}$ specifies joint position targets relative to a default pose.
The proprioceptive observation consists of the joint positions and velocities,
the base angular velocity, the projected gravity, and the previous action, and
is subject to sensor noise; the history $h_t$ stacks the ten most recent
observations. The state $s_t$ comprises the root pose and velocity together
with the joint positions and velocities, from which all body poses follow by
forward kinematics.

\paragraph{Reward and termination.}
We use a standard motion-tracking reward
\citep{liao2026beyondmimic,liao2026supermimic}, which applies Gaussian kernels
to the errors in body positions, orientations, and velocities and in the root
pose, and penalizes the action rate and joint-limit violations. An episode
terminates when the root height or tilt deviates from the reference beyond a
fixed threshold \citep{liao2026supermimic}, or when the root position deviates
from it by more than 1\,m. In imagined rollouts, a smooth relaxation of this
criterion yields a termination probability $p_k$ at every step, which defines
the survival probability $S_t = \prod_{k<t} (1 - p_k)$ in
\cref{eq:objective}.

\paragraph{Domain randomization.}
We randomize the foot friction, the joint calibration offsets, and the center
of mass of the torso. These parameters form the simulation context $\simctx$,
which is provided to the world model and the critic.

\subsection{Reference Generation}
\label{app:data}

We generate all reference trajectories by motion matching
(\cref{sec:method:data}), building on the publicly released matcher and motion
databases of \php{} \citep{wu2026php}. \emph{Scenarios} are composed into
motions with obstacles, the terrain of each clip is randomized into several
variants, and the clips are filtered and split into training and held-out
sets. \Cref{tab:data} summarizes the resulting dataset.

\begin{table}[ht]
  \caption{\textbf{Reference clips.} Released clips are taken from the public
    training sets; generated clips are produced by our pipeline and counted
    after filtering.}
  \label{tab:data}
  \centering
  \small
  \begin{tabular}{@{}lrrrr@{}}
    \toprule
    & Released & Generated & Clips & Hours \\
    \midrule
    Single obstacle (16 types)        & 196 & 319 & 515 & 1.5 \\
    Courses (two or three obstacles)  & 0   & 508 & 508 & 3.1 \\
    Locomotion                        & 100 & 495 & 595 & 2.2 \\
    \midrule
    Total                             & 296 & 1{,}322 & 1{,}618 & 6.8 \\
    \bottomrule
  \end{tabular}
\end{table}

\paragraph{Motion matching.}
The matcher maintains one locomotion database and one database per parkour
skill, each containing human motion retargeted to the G1 and its mirrored
counterpart. A scenario is a sequence of steps of three types: standing,
moving at a specified speed and turning rate for a specified duration, and
performing a skill. During a locomotion step, the matcher queries the
locomotion database every 0.1\,s for the frame that best matches the current
foot positions and velocities, the hip velocity, and the root trajectory
predicted from the desired velocity and heading, and blends into the motion
from that frame. When a skill is triggered, the query is restricted to the
annotated entry frames of the skill clip, which is then played to its end; its
obstacle is placed by applying the obstacle's pose relative to the root at the
matched frame to the robot's current root pose. Matching then resumes in the
locomotion database. Motions are generated at 60\,Hz and resampled to 50\,Hz.

\paragraph{Single-obstacle scenarios.}
Each of the 16 obstacle types of \cref{sec:exp:setup} has a dedicated
scenario, in which the robot typically stands for 1\,s, moves straight for
1\,s, continues for 0.3 to 2\,s while turning at 0, $\pm 45$, or
$\pm 90\,^\circ$/s, traverses the obstacle, moves straight for a short
segment, and stands. A step or a climb is traversed either with a single skill
or with an ascending skill, a segment on top of the box, and a descending
skill. Each scenario enumerates a grid over the turning rate, the duration of
the turning segment, and the time on top of the box, and approaches the
obstacle at the gait at which its skill was captured: a walk at 0.8\,m/s or a
run at 2.2\,m/s. We use the released clips for four types (steps and 76\,cm
climbs, at low and high speed) and generate the remaining twelve.

\paragraph{Courses.}
To cover skill composition, courses chain two or three obstacles, each drawn
uniformly from the 16 types (from the four released types in a first set of
160 courses). Each obstacle is preceded by a straight segment of 1\,s and a
turning segment of 0.6, 0.9, 1.2, or 1.5\,s, and is traversed as in the
single-obstacle scenario of its type, with the time on top of the box drawn
from the values of that scenario. Turning at $90\,^\circ$/s is used only
before the first obstacle, and each course ends with a straight segment of 1
to 1.5\,s and standing.

\paragraph{Locomotion.}
A locomotion scenario consists of standing for 2\,s, up to ten segments, and
standing again. Each segment is drawn uniformly from the five walking and five
running commands and lasts 0.5 to 3\,s (at least 1.2\,s when running); the
sequence terminates after each segment with probability 0.15. Every second
clip contains 5 to 15 boxes beside the path, each with a clearance of at least
0.35\,m and within 1.5\,m of it. The released set contains the first 100 clips
of this seeded sequence, and we generate the following 500.

\paragraph{Commands.}
Each scenario step is labeled with one of twelve directional commands: stand;
walk or run, each straight or turning at 45 or $90\,^\circ$/s to either side;
and move backward. During a skill, the command is to move straight at the
approach gait, except for the two walking-speed rolls off a box, which are
labeled as moving backward. The per-frame command is provided to the policy as
a 15-dimensional one-hot vector, of which three entries are unused.

\paragraph{Terrain variants.}
We generate ten terrain variants per clip. In an obstacle clip, each box is
widened laterally, independently on each side, from its original half-width to
at most 0.75\,m, giving widths between 0.4 and 1.5\,m. In a locomotion clip
with boxes, the same number of boxes is resampled beside the path. The first eight variants are used for training and the remaining two for
evaluation.

\paragraph{Filtering and split.}
Since the matcher places each obstacle without accounting for the rest of the
trajectory, we discard a generated clip if any body of the reference
penetrates a box by more than 2\,cm, or if its terrain requires more than the
16 boxes that our simulator supports per environment. Together with one
locomotion clip for which box placement failed, this leaves 319 of 333
single-obstacle clips, 508 of 560 courses, and 495 of 500 locomotion clips. Of
the resulting 1{,}618 clips, we hold out 296: about one in nine of the released
clips, one in five of the generated single-obstacle clips and courses, and the
last 100 generated locomotion clips.

\subsection{Training Procedure}
\label{app:training}

\Cref{alg:training} details the training loop of \cref{sec:method:training}.
The initial states of the imagined rollouts are sampled from the replay buffer
together with the real states that precede them, which initialize the
proprioceptive history and the buffer of delayed depth images. During an
imagined rollout, the visual policy receives the depth image rendered from the
imagined state $\ell_t$ steps earlier and the reference command of the current
step, and both policies act without exploration noise. The probes of
\cref{sec:method:worldmodel} are placed at the centers of the collision
spheres and at the endpoints of the collision capsules of the robot, which
gives $P = 48$ for the G1; the terrain features are provided to the critic as
well as to the world model.

One training iteration corresponds to one simulator step of all environments.
We keep the replay ratio of the underlying model-based framework
\citep{liao2026supermimic}: with 4{,}096 parallel environments, a round of
world-model and policy updates is performed on two of every five simulator
steps on average. All per-iteration timings reported in the paper are
therefore averages over iterations.

\begin{algorithm}[ht]
  \caption{Joint training of the motion tracker and the visual policy}
  \label{alg:training}
  \begin{algorithmic}[1]
    \STATE {\bfseries Input:} reference trajectories with terrain; simulator with $N$ parallel environments, half assigned to each policy
    \REPEAT
    \STATE Render $I$ for each environment of the visual policy from its state $\ell$ steps earlier
    \STATE Act with $a = D_\theta(z, h) + \epsilon$, where $z$ is the latent of the assigned policy; step the simulator; store the transition
    \IF{an update is due according to the replay ratio}
    \STATE Fit $\wm$ on windows sampled from the buffer (\cref{eq:worldmodel_loss}, with terrain features $\terrain$)
    \STATE Sample $B$ initial states with their preceding states, half for each policy
    \FOR{$t = 0$ {\bfseries to} $H-1$}
    \STATE Visual half: $I_t \leftarrow \sg\big(\render(\hat s_{t-\ell_t})\big)$, $z_t \leftarrow z^{\mathrm{v}}_t$; tracker half: $z_t \leftarrow z^{\mathrm{m}}_t$
    \STATE $a_t \leftarrow D_\theta(z_t, h_t)$; \quad $\hat s_{t+1} \leftarrow \wm(\hat s_t, a_t, \simctx, \terrain(\hat s_t))$; evaluate the tracking reward of $\hat s_{t+1}$
    \ENDFOR
    \STATE Update the policy parameters $\theta$ (both encoders and the shared decoder) along $\nabla_\theta \big(J(\theta) - \mathcal{L}_{\mathrm{align}}\big)$ (\cref{eq:objective,eq:latent}), where $\mathcal{L}_{\mathrm{align}}$ updates only the visual encoder; fit $\critic$ to $\lambda$-returns
    \ENDIF
    \UNTIL{the iteration budget is exhausted}
  \end{algorithmic}
\end{algorithm}

\subsection{Hyperparameters}
\label{app:hyperparameters}

\Cref{tab:hyperparameters} lists the hyperparameters used for all runs of our
method in this paper. Hyperparameters shared with state-based motion tracking
follow the public implementation of the underlying framework
\citep{liao2026supermimic}, except that we use a ten-step proprioceptive
history; the remaining ones belong to the components introduced in
\cref{sec:method}.

\begin{table}[ht]
  \caption{\textbf{Hyperparameters of our method.}}
  \label{tab:hyperparameters}
  \centering
  \small
  \begin{tabular}{@{}p{0.33\textwidth}p{0.6\textwidth}@{}}
    \toprule
    \multicolumn{2}{@{}l}{\emph{Simulation}} \\
    Parallel environments & 4{,}096 \\
    Control frequency & 50\,Hz \\
    Exploration noise on actions & Gaussian, standard deviation 0.1 \\
    Replay buffer & most recent 1{,}000 steps of every environment \\
    Termination & root height or tilt deviation beyond a fixed threshold; root position deviation above 1\,m \\
    Terrain variants used for training & 8 of 10 per clip \\
    \midrule
    \multicolumn{2}{@{}l}{\emph{World model}} \\
    Architecture & MLP with three hidden layers of 2{,}048 units, layer normalization, GELU \\
    Inputs & state, action, simulation context $\simctx$, terrain features $\terrain$ ($4 \times 48$ values) \\
    Training & 10 batches of 2{,}048 windows per update round; 8-step autoregressive loss \\
    Distance threshold $\rho$ & 0.25\,m \\
    \midrule
    \multicolumn{2}{@{}l}{\emph{Policy and critic}} \\
    Depth encoder & three convolutional layers (16, 32, and 64 channels; stride 2; ELU), followed by a linear layer with 128 output features \\
    Encoder and decoder MLPs & hidden layers of 2{,}048, 1{,}024, 512, and 256 units \\
    Latent & 32 dimensions, $\tanh$ \\
    Proprioceptive history & 10 steps \\
    Imagined rollouts per update & 4{,}096 (2{,}048 per policy) \\
    Imagination horizon $H$ & 32 steps \\
    Discount $\gamma$, critic $\lambda$-return & 0.99, 0.95 \\
    Critic & MLP with hidden layers of 256 and 128 units; 5 epochs of 4 minibatches per update \\
    \midrule
    \multicolumn{2}{@{}l}{\emph{Optimization (world model, policy, and critic)}} \\
    Optimizer & Muon \citep{jordan2024muon} for the hidden-layer weight matrices of the MLPs; Adam for all remaining parameters, including the convolutional layers \\
    Learning rate & $2 \times 10^{-4}$ \\
    Adam $(\beta_1, \beta_2)$ & $(0.9, 0.95)$ for the policy; $(0.9, 0.999)$ for the world model and the critic \\
    Gradient clipping (policy) & global norm 1.0; element-wise 0.1 \\
    \midrule
    \multicolumn{2}{@{}l}{\emph{Camera}} \\
    Image & $58 \times 87$ pixels, depth clipped to $[0.3, 3]$\,m \\
    Latency & 3 or 4 control steps, sampled per image \\
    Noise & per-pixel noise and per-episode offset (standard deviation 3\,cm each); pixel shuffling and dropout at depth edges; holes \citep{wu2026php} \\
    Camera pose perturbation & up to 2.5\,cm and $3^\circ$, per episode \\
    Robot body & rendered in view, as capsules \\
    \midrule
    \multicolumn{2}{@{}l}{\emph{Joint training (absent in the visual-policy-only variant)}} \\
    Fraction of environments and imagined rollouts assigned to the motion tracker & one half \\
    Latent alignment weight $\beta$ & 0.1 \\
    \bottomrule
  \end{tabular}
\end{table}

\section{Baseline Details}
\label{app:baseline_details}

This section provides the settings of the methods compared with ours in
\cref{sec:exp:efficiency}: the multi-stage training pipeline of \php{}
(\cref{app:php}) and the alternative learning paradigms
(\cref{app:baselines}).

\subsection{Comparison with \php}
\label{app:php}

This section complements the comparison in \cref{sec:exp:efficiency} with the
training settings of the reproduced baseline, its evaluation, and the
evaluation of the released policy.

\paragraph{Training.} We use the public mjlab port \citep{parkourmjlab}
without modification, on our training split of the five released motion
datasets (\cref{sec:exp:setup}) and on the eight terrain variants used to
train our method. The teachers are trained with 2{,}048 parallel environments
and the student with 1{,}024, with 24 control steps per environment per
iteration. The teachers are trained for 20{,}000 iterations, which is the
registered default of the port and the number reported in the original paper
\citep{wu2026php}; the student is trained for 30{,}000 iterations, the default
of the port. Training the five teachers takes 4.7, 4.4, 4.6, 5.7,
and 5.6 hours (locomotion, low step, high step, low climb, and high climb),
and training the student takes 16.0 hours, all on the same GPU model as our
runs. The original paper reports 16{,}384 parallel environments and finds that
distillation improves with rollout throughput \citep{wu2026php}. The
reproduction therefore measures what the pipeline achieves at this smaller
scale, not the performance of \php{} as originally trained.

\paragraph{Evaluation.} We roll out the reproduced student in its own
environment on our held-out clips and unseen terrain variants, and score the
recorded motions with our success criterion. We additionally evaluate the
sensitivity of the reproduced policy to evaluation settings and the train/test
split.

\emph{Evaluation settings.} At the checkpoint of 17{,}000 iterations, the student succeeds in 29 of 40 trials
with a foot friction of 1.0 and depth noise (the condition of
\cref{fig:php}), in 27 with the default play settings of the port, and in 29
with a foot friction of 1.0 and noise-free depth.

\emph{Training-set performance.} The final checkpoint of the student succeeds
on 130 of 176 training obstacle clips (74\%) and on 15 of 20 held-out clips,
both on a terrain variant seen during training. For comparison, the final checkpoint of each of the three seeds of our
method succeeds on all 176 of these training clips and on all 20 held-out
clips on the same variant.

\paragraph{Released policy.} The released policy is provided as two ONNX
files, which we evaluate in our simulator with the camera model it was trained
for (robot body in view, depth noise, and a latency of 3 to 4 control steps).
Its robot model, joint order, default pose, and gains match those of our
environment. It succeeds on all 20 held-out obstacle clips on each of the two
unseen terrain variants. The original paper does not report its training time.

\subsection{Learning-Paradigm Baselines}
\label{app:baselines}

This section provides the settings of the baselines in the comparison across
learning paradigms (\cref{sec:exp:efficiency}, \cref{fig:learning_paradigms}).
All baselines train the visual policy of our method with the same network
architecture, simulator, motion clips, camera model, reward, termination
criteria, number of environments, GPU model, and evaluation protocol
(\cref{tab:hyperparameters}); they differ in how the visual policy is
optimized. Each baseline is run with three seeds, and \cref{tab:baselines}
lists its settings.

\begin{table}[ht]
  \caption{\textbf{Settings of the learning-paradigm baselines.} A simulator
    rollout consists of 24 control steps of 4{,}096 environments; an imagined
    rollout consists of 32 steps from 4{,}096 initial states in the world
    model. Training times are per seed on a single GPU.}
  \label{tab:baselines}
  \centering
  \small
  \setlength{\tabcolsep}{4pt}
  \begin{tabular}{@{}lcccc@{}}
    \toprule
    & \multicolumn{2}{c}{Two-stage} & \multicolumn{2}{c}{Single-stage} \\
    \cmidrule(lr){2-3}\cmidrule(l){4-5}
    & DAgger & DAgger with PPO & Model-based PPO & Model-free PPO \\
    \midrule
    Data per update & simulator rollout & simulator rollout & imagined rollout & simulator rollout \\
    Epochs $\times$ minibatches per update & $2 \times 8$ & $2 \times 96$ & $5 \times 4$ & $5 \times 4$ \\
    Policy learning rate & $3 \times 10^{-4}$ & adaptive, from $3 \times 10^{-4}$ & adaptive, from $3 \times 10^{-5}$ & adaptive, from $3 \times 10^{-5}$ \\
    Action noise (standard deviation) & 0.1, fixed & learned, from 0.01 & learned, from 1.0 & learned, from 0.5 \\
    Entropy coefficient & -- & 0.001 & 0.005 & 0 \\
    Iterations & 14{,}000 & 14{,}000 & 38{,}000 & 28{,}000 \\
    Teacher training (hours) & 4.1 & 4.1 & -- & -- \\
    Visual policy training (hours) & 6.3 & 8.2 & 11.2 & 20.8 \\
    \bottomrule
  \end{tabular}
\end{table}

\paragraph{PPO settings.}
The three baselines that use PPO \citep{schulman2017ppo} share one
implementation: the clipped surrogate objective with a clip range of 0.2, a
discount of 0.99, generalized advantage estimation \citep{schulman2016gae}
with $\lambda = 0.95$, gradient clipping at a norm of 1, and a Gaussian policy
with one learned standard deviation per action dimension. The policy learning
rate is adapted to keep the KL divergence of each update near 0.01, and the
critic uses a fixed learning rate of $10^{-3}$. The critic is identical to
that of our method: it receives the full state, the reference motion, the
simulation context, and the terrain features.

\paragraph{Teacher.}
Both two-stage baselines distill a privileged motion tracker: a state-based
tracker trained with our terrain-aware world model and the settings of
\cref{tab:hyperparameters}, without the camera. It is trained for
100{,}000 iterations, which takes 4.0 to 4.1 hours. One teacher is trained per
seed and shared by the two students of that seed. The student curves in
\cref{fig:learning_paradigms} are offset by the training time of their
teacher.

\paragraph{DAgger.}
The student acts in the simulator, the frozen teacher labels the visited
states with its own actions, and the student regresses onto these labels
\citep{ross2011dagger}. The decoder of the student is initialized from that of
the teacher, and its visual encoder is trained from scratch; a student trained
entirely from scratch performed slightly worse.

\paragraph{DAgger with PPO.}
This baseline follows the student training schedule of \php{}
\citep{wu2026php}. The policy loss is
$w \, \mathcal{L}_{\text{PPO}} + 10 \, (1 - w) \, \mathcal{L}_{\text{DAgger}}$,
where $\mathcal{L}_{\text{DAgger}}$ is the regression loss above and
$\mathcal{L}_{\text{PPO}}$ is the PPO loss on the tracking reward of our
method. The PPO weight $w$ increases linearly from 0 to 0.9 over the first
9{,}000 iterations and is held at 0.9 thereafter. While $w \le 0.1$, the
action noise is not learned and the learning rate is not adapted. The number
of gradient steps, the initial action noise, and the entropy coefficient
follow the same schedule. We use more gradient steps than for the DAgger
baseline ($2 \times 96$ instead of $2 \times 8$), as a pilot run with fewer
steps performed worse. The student is trained from scratch. A DAgger-only
control ($w = 0$ throughout) with the same number of gradient steps also
performed worse than the combined objective.

\paragraph{Model-based PPO.}
The policy update of \cref{alg:training} is replaced by PPO on the same
imagined rollouts of the visual policy, without the motion tracker and with
the same world model, batch size, and horizon. In the simulator, actions are
sampled from the same Gaussian policy. The policy learning rate is initialized
at $3 \times 10^{-5}$, and the standard deviations use a fixed learning rate
of $3 \times 10^{-4}$. Each imagined step is weighted in the PPO loss by the
survival probability of its rollout up to that step. Each seed is trained for
38{,}000 iterations.

\paragraph{Model-free PPO.}
The same PPO update is applied to simulator rollouts, with the learning rates
of the model-based baseline. The exploration-noise setting
(\cref{tab:baselines}) was selected in short pilot runs on the first seed.
Each seed is trained for 28{,}000 iterations, which corresponds to 20.6 to
21.0 hours and $2.8 \times 10^{9}$ simulator steps;
\cref{fig:learning_paradigms} shows the first 14 hours.

Neither PPO baseline reliably learned obstacle traversal under the tested
configurations and training budgets: no checkpoint of any seed completes more
than 2 of the 185 trials.

\section{Additional Results}
\label{app:results}

This section presents additional results that complement
\cref{sec:experiments}, each with its own protocol: training efficiency
(\cref{app:samples,app:profiling}), the main benchmark
(\cref{app:kinds,app:robustness}), the learned world model
(\cref{app:worldmodel,app:gradient}), the choice of optimizer
(\cref{app:optimizer}), and generalization to unseen terrain and courses,
command following, and cross-simulator transfer
(\cref{app:generalization,app:commands,app:cross_sim}).

\subsection{Sample Efficiency}
\label{app:samples}

\begin{figure}[!ht]
  \centering
  \includegraphics[width=0.48\textwidth]{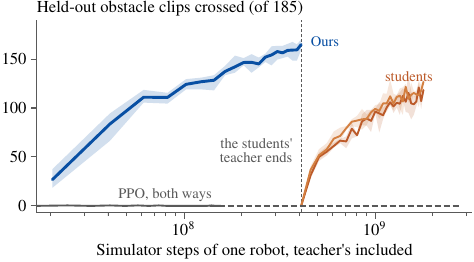}
  \caption{\textbf{Sample efficiency.} Performance of the methods in
    \cref{fig:learning_paradigms} versus simulator steps (control steps of a
    single environment), on a logarithmic axis. Our method and model-based PPO
    take one simulator step of 4{,}096 environments per iteration, whereas
    model-free PPO and the students of the two-stage baselines take 24; the
    students start after the $4.1\times10^{8}$ steps of their teacher (dashed
    line). Lines indicate the mean over seeds and shaded regions the range;
    both PPO baselines remain near zero.}
  \label{fig:samples}
\end{figure}

\Cref{fig:samples} replots \cref{fig:learning_paradigms} against the number of
simulator steps. The advantage of our method is larger in simulator steps than
in wall-clock time, because most of its training time is spent on updates with
imagined rollouts rather than on simulation (\cref{fig:cost}). In contrast,
each student of the two-stage baselines consumes about $1.4\times10^{9}$
simulator steps in addition to those of its teacher.

\FloatBarrier
\subsection{Computational Cost Breakdown}
\label{app:profiling}

Vision adds about 127\,ms to each training iteration, 88\% of it in the policy
update. This section describes how the breakdown of \cref{fig:cost} is
measured and reports it by training stage.

\paragraph{Protocol.}
We time short training runs of 400 iterations each, on the same GPU model as
the training runs, with 4{,}096 environments and the dataset of the main
benchmark. The training log reports, every ten iterations, the time spent on
data collection, on world-model fitting, and on the policy update, where the
latter comprises the imagined rollouts, the backward pass through them, and
the critic update. We discard the first ten reports and average the following
31 (\cref{tab:profile}).

\paragraph{Attribution.}
We attribute to each component the time saved by removing it, so the
components in \cref{fig:cost} are differences between rows of
\cref{tab:profile}. Each indented row removes one component from the
configuration above it:
\begin{itemize}
  \item \emph{Image post-processing:} the time saved without the sensor noise
    model.
  \item \emph{Depth rendering:} the time added by the camera beyond its noise
    model, split into the rendering of the robot's own body and of the
    terrain. Without the camera, the encoder still runs on a constant image.
  \item \emph{Visual encoding and policy update:} the remaining difference
    between the configuration with a constant image and the state-based
    tracker, i.e., the depth encoder, the latent alignment loss, and the
    handling of delayed images.
\end{itemize}
To determine how much of the last component is due to the convolutional
network of the encoder, a second set of runs under the same protocol replaces
this network with constant features. These runs reproduce the two totals of
the first set to within 1\%; we use them only to obtain the network's share of
the remaining time (55\% in data collection and 75\% in the policy update),
which we apply to the timings of the first set.

\paragraph{Results.}
\Cref{tab:profile_breakdown} reports the resulting breakdown by training
stage. Most of the added time is incurred in the policy update, where every
step of the imagined rollouts renders, post-processes, and encodes a depth
image and the backward pass propagates through the encoder. Within depth
rendering, rendering the robot's own body costs about four times as much as
rendering the terrain.

\begin{table}[!ht]
  \caption{\textbf{Profiling configurations.} Time in seconds per ten training
    iterations for the configurations underlying \cref{fig:cost}. Each
    indented row removes the named component from the configuration above it.}
  \label{tab:profile}
  \centering
  \small
  \begin{tabular}{@{}lcccc@{}}
\toprule
Configuration & \shortstack{Data\\collection} & \shortstack{World-model\\fitting} & \shortstack{Policy\\update} & Total \\
\midrule
State-based tracker & 0.209 & 0.459 & 0.733 & 1.401 \\
Ours & 0.364 & 0.459 & 1.851 & 2.674 \\
\quad without depth noise & 0.336 & 0.459 & 1.689 & 2.484 \\
\quad without the robot in view & 0.300 & 0.459 & 1.582 & 2.341 \\
\quad with a constant image & 0.241 & 0.459 & 1.370 & 2.071 \\
Visual policy only & 0.414 & 0.460 & 2.803 & 3.676 \\
\quad without depth noise & 0.357 & 0.460 & 2.531 & 3.348 \\
\quad without the robot in view & 0.339 & 0.460 & 2.249 & 3.048 \\
\quad with a constant image & 0.244 & 0.460 & 1.827 & 2.532 \\
\midrule
\multicolumn{5}{@{}l}{\emph{Second set of runs, for the depth encoder}} \\
State-based tracker & 0.216 & 0.459 & 0.737 & 1.413 \\
Ours & 0.357 & 0.460 & 1.869 & 2.685 \\
\quad without the encoder's CNN & 0.334 & 0.459 & 1.376 & 2.169 \\
\quad with a constant image & 0.235 & 0.459 & 1.374 & 2.068 \\
\quad with a constant image, without the CNN & 0.225 & 0.459 & 0.895 & 1.579 \\
\bottomrule
\end{tabular}

\end{table}

\begin{table}[!ht]
  \caption{\textbf{Time added by vision, by component and training stage,} in
    milliseconds per training iteration. The time for world-model fitting is
    unchanged.}
  \label{tab:profile_breakdown}
  \centering
  \small
  \begin{tabular}{@{}lccc@{}}
\toprule
Added by vision & Data collection & Policy update & Total \\
\midrule
Depth rendering & 9.5 & 31.9 & 41.3 \\
\quad of the terrain & 3.0 & 5.0 & 8.0 \\
\quad of the robot's own body & 6.4 & 26.9 & 33.3 \\
Image post-processing & 2.8 & 16.2 & 19.0 \\
Visual encoding and policy update & 3.2 & 63.8 & 67.0 \\
\quad convolutional network of the depth encoder & 1.8 & 48.0 & 49.8 \\
\quad rest & 1.5 & 15.8 & 17.2 \\
\midrule
Total & 15.5 & 111.8 & 127.4 \\
\bottomrule
\end{tabular}

\end{table}

\FloatBarrier
\subsection{Results by Obstacle Type}
\label{app:kinds}

\paragraph{Command schedules.}
On the main benchmark, the commands of a clip are issued on a
\emph{time-based} schedule, i.e., at the times recorded in the clip. The
tables in this section additionally report results with a
\emph{progress-based} schedule, which issues the same commands according to
the robot's progress along the route and steers the robot back toward the
route on straight segments, emulating a human operator.

\paragraph{Results.}
\Cref{tab:kinds} reports the results by obstacle type for the final checkpoint
of each seed of our method on the first unseen terrain variant, together with
those of the released \php{} policy on the same clips. Low and high speed
refer to the approach. Rolls other than the high roll, as well as the jump,
occur only in courses. With the time-based schedule, our method succeeds on 81
to 83 of the 83 single-obstacle clips across seeds; most of its failures occur
in the multi-obstacle courses. \Cref{tab:kinds_trials} pools both unseen
terrain variants and the three seeds, and additionally reports the state-based
tracker.

\begin{table}[!ht]
  \caption{\textbf{Successful held-out obstacle clips by obstacle type.} Ours:
    final checkpoints of seeds 1, 2, and 3. The released \php{} policy is
    included for reference; it was trained on steps and 76\,cm climbs, the
    types covered by the publicly released training sets.}
  \label{tab:kinds}
  \centering
  \small
  \begin{tabular}{lccccc}
\toprule
 & & \multicolumn{2}{c}{Ours (seeds 1 / 2 / 3)} & \multicolumn{2}{c}{Released PHP policy} \\
\cmidrule(lr){3-4}\cmidrule(l){5-6}
Type & Clips & Time-based & Progress-based & Time-based & Progress-based \\
\midrule
Step, low speed & 6 & 6 / 6 / 6 & 6 / 6 / 6 & 6 & 6 \\
Step, high speed & 7 & 7 / 7 / 7 & 7 / 7 / 7 & 7 & 7 \\
58 cm climb, low speed & 8 & 8 / 8 / 8 & 8 / 8 / 8 & 1 & 7 \\
58 cm climb, high speed & 8 & 8 / 8 / 8 & 8 / 7 / 8 & 6 & 6 \\
76 cm climb, low speed & 4 & 4 / 4 / 4 & 4 / 4 / 4 & 4 & 4 \\
76 cm climb, high speed & 4 & 4 / 4 / 3 & 4 / 4 / 4 & 4 & 4 \\
94 cm climb, low speed & 3 & 3 / 3 / 3 & 3 / 3 / 3 & 0 & 1 \\
94 cm climb, high speed & 3 & 2 / 3 / 3 & 2 / 3 / 3 & 0 & 0 \\
High roll, 1.34 m wall & 6 & 6 / 6 / 6 & 6 / 6 / 6 & 0 & 0 \\
Hurdle & 10 & 10 / 10 / 10 & 9 / 9 / 10 & 0 & 0 \\
Dash vault & 10 & 9 / 10 / 9 & 8 / 10 / 9 & 3 & 4 \\
Speed vault & 4 & 4 / 4 / 4 & 3 / 3 / 4 & 0 & 0 \\
Cat vault & 10 & 10 / 10 / 10 & 10 / 10 / 10 & 1 & 3 \\
Courses of steps and 76 cm climbs & 38 & 34 / 34 / 32 & 36 / 37 / 37 & 24 & 27 \\
Courses with other types & 64 & 47 / 56 / 52 & 52 / 46 / 50 & 4 & 8 \\
All & 185 & 162 / 173 / 165 & 166 / 163 / 169 & 60 & 77 \\
\bottomrule
\end{tabular}

\end{table}

\begin{table}[!ht]
  \caption{\textbf{Successful trials by obstacle type} on the two terrain
    variants held out from training. Ours: final checkpoints of three seeds,
    i.e., six trials per clip. State-based tracker: one seed, i.e., two trials
    per clip, with the time-based schedule.}
  \label{tab:kinds_trials}
  \centering
  \small
  \setlength{\tabcolsep}{3pt}
  \begin{tabular}{lrccc}
\toprule
Obstacle type & Clips & Ours, time-based & Ours, progress-based & State-based tracker \\
\midrule
Step, low speed & 6 & 36/36 & 35/36 & 12/12 \\
Step, high speed & 7 & 41/42 & 41/42 & 14/14 \\
58 cm climb, low speed & 8 & 48/48 & 48/48 & 16/16 \\
58 cm climb, high speed & 8 & 47/48 & 47/48 & 16/16 \\
76 cm climb, low speed & 4 & 24/24 & 24/24 & 8/8 \\
76 cm climb, high speed & 4 & 22/24 & 24/24 & 8/8 \\
94 cm climb, low speed & 3 & 18/18 & 18/18 & 6/6 \\
94 cm climb, high speed & 3 & 16/18 & 16/18 & 6/6 \\
High roll, 1.34 m wall & 6 & 36/36 & 35/36 & 12/12 \\
Hurdle & 10 & 59/60 & 57/60 & 20/20 \\
Dash vault & 10 & 58/60 & 56/60 & 20/20 \\
Speed vault & 4 & 24/24 & 20/24 & 6/8 \\
Cat vault & 10 & 60/60 & 60/60 & 20/20 \\
Courses of steps and 76 cm climbs & 38 & 201/228 & 213/228 & 76/76 \\
Courses with other types & 64 & 308/384 & 313/384 & 126/128 \\
All & 185 & 998/1110 & 1007/1110 & 366/370 \\
\bottomrule
\end{tabular}

\end{table}

\FloatBarrier
\subsection{Tracking Error and Pushes}
\label{app:robustness}

\paragraph{Tracking error.}
\Cref{tab:tracking} reports the deviation of the robot's motion from the
reference, which is provided to the state-based tracker but never observed by
the visual policy. Accordingly, the world-frame error of the visual policy is
considerably larger than that of the tracker (34 to 36\,cm compared with
5.6\,cm on clips with obstacles). After aligning the reference to the robot's
anchor body, the error is 6.4 to 6.7\,cm, compared with 3.0\,cm for the
tracker: the deviation is mostly a global offset of the robot relative to the
reference rather than a difference in the whole-body motion.

\paragraph{Pushes.}
\Cref{tab:pushes} reports the results when the robot is subjected to pushes
during evaluation. Pushes of 0.25\,m/s have little effect on our method (160
to 167 successful clips, compared with 162 to 173 without pushes). The number
of successful clips decreases to 139 to 155 at 0.5\,m/s and to 68 to 73 at
1\,m/s, where the state-based tracker also drops to 100.

\begin{table}[!ht]
  \caption{\textbf{Tracking error.} Mean body position error with respect to
    the reference over a clip, in the world frame and after aligning the
    reference to the robot's anchor body, and mean joint-angle error, on the
    held-out clips completed by the tracker and by all three seeds of our
    method. Ours: range over three seeds, with the time-based schedule.}
  \label{tab:tracking}
  \centering
  \small
  \setlength{\tabcolsep}{3pt}
  \begin{tabular}{lrccc}
\toprule
Clips and policy & Clips & World frame (cm) & Anchor-aligned (cm) & Joints (rad) \\
\midrule
Clips with obstacles: ours & 161 & 34.4--35.6 & 6.4--6.7 & 0.127--0.129 \\
Clips with obstacles: state-based tracker & 161 & 5.6 & 3.0 & 0.063 \\
Open ground: ours & 107 & 55.9--91.3 & 5.9--6.1 & 0.126--0.133 \\
Open ground: state-based tracker & 107 & 4.6 & 2.2 & 0.052 \\
\bottomrule
\end{tabular}

\end{table}

\begin{table}[!ht]
  \caption{\textbf{Robustness to pushes.} Successful held-out obstacle clips
    (of 185, time-based schedule) under pushes applied every 1 to 3\,s. The
    push magnitude is the largest instantaneous change of the root's
    horizontal velocity. Ours and the visual-policy-only variant: range over
    three seeds, trained without pushes. Trained with pushes: one seed of the
    visual-policy-only variant, trained with pushes of up to 0.1\,m/s.}
  \label{tab:pushes}
  \centering
  \small
  \begin{tabular}{lcccc}
\toprule
Push (m/s) & Ours & Visual policy only & \quad trained with pushes & State-based tracker \\
\midrule
0 & 162--173 & 147--160 & 148 & 183 \\
0.25 & 160--167 & 144--151 & 145 & 181 \\
0.5 & 139--155 & 124--132 & 137 & 162 \\
1 & 68--73 & 61--71 & 73 & 100 \\
\bottomrule
\end{tabular}

\end{table}

\FloatBarrier
\subsection{World-Model Prediction Accuracy}
\label{app:worldmodel}

\paragraph{Protocol.}
For \cref{tab:worldmodel}, the final policy of each seed controls 1{,}024
robots for 300 control steps on the held-out clips, with the domain
randomization of training and with depth observations. Starting from every
fourth recorded state, we roll out the world model on the recorded actions for
1, 8, and 32 steps, discard windows in which an episode terminates, and
compare the predictions with the recorded states. Each window is assigned to a
contact class according to which parts of the robot touch a box during the
window, as determined from the probes of \cref{sec:method:worldmodel}. Each
seed yields about 75{,}000 windows at one step and 64{,}000 at 32 steps, about
a quarter of which involve contact; the table reports the average over the
three seeds. For the columns with hidden boxes, the terrain features of the
same model are computed as if no obstacles were present.

\paragraph{Results.}
With the terrain features, the prediction error under obstacle contact remains
close to the error without contact: after 8 steps, the root position error is
0.25 to 0.50\,cm in contact, compared with 0.21\,cm without. Hiding the boxes
from the same model raises this error to more than 10\,cm, which confirms that
the model relies on the terrain features to predict contact. A world model
trained without the features reaches 1.4 to 3.5\,cm.

\begin{table}[!ht]
  \caption{\textbf{Open-loop prediction error of the world model with respect
    to the simulator:} root position error and root-mean-square joint-angle
    error. ``With'' and ``Hidden'' refer to the world models of the three
    seeds of our method (means), the latter with terrain features computed as
    if no obstacles were present. ``Without'' refers to a world model trained
    without terrain features (in the visual-policy-only setting), evaluated on
    the states visited by the first seed of our method.}
  \label{tab:worldmodel}
  \centering
  \small
  \setlength{\tabcolsep}{3pt}
  \begin{tabular}{lcccccc}
\toprule
 & \multicolumn{3}{c}{Root position (cm)} & \multicolumn{3}{c}{Joint angles (rad)} \\
\cmidrule(lr){2-4}\cmidrule(lr){5-7}
Horizon and contact & With & Hidden & Without & With & Hidden & Without \\
\midrule
1 step, no contact with a box & 0.02 & 0.02 & 0.03 & 0.003 & 0.003 & 0.004 \\
1 step, feet on a box & 0.02 & 0.23 & 0.05 & 0.003 & 0.024 & 0.005 \\
1 step, hand, knee or body on a box & 0.04 & 0.17 & 0.10 & 0.004 & 0.014 & 0.008 \\
8 steps, no contact with a box & 0.21 & 0.22 & 0.43 & 0.006 & 0.007 & 0.012 \\
8 steps, feet on a box & 0.25 & 12.99 & 1.43 & 0.008 & 0.162 & 0.030 \\
8 steps, hand, knee or body on a box & 0.50 & 10.23 & 3.53 & 0.016 & 0.165 & 0.075 \\
32 steps, no contact with a box & 2.59 & 2.60 & 4.34 & 0.019 & 0.019 & 0.036 \\
32 steps, feet on a box & 3.04 & 90.96 & 16.43 & 0.023 & 0.249 & 0.085 \\
32 steps, hand, knee or body on a box & 4.49 & 69.61 & 34.42 & 0.040 & 0.252 & 0.174 \\
\bottomrule
\end{tabular}

\end{table}

\paragraph{Terrain representations.}
\Cref{tab:terrain_world_model} repeats this measurement for the world models
of the terrain ablation (\cref{tab:terrain_ablation}), each taken from the
final checkpoint of its own run. The table has two blocks:
\begin{itemize}
  \item \emph{Upper block.} The robots are controlled by the policy of the
    same run, so each model is evaluated on the state distribution it was
    trained on. \Cref{tab:terrain_ablation} reports the 8-step errors of this
    block with the two contact classes pooled.
  \item \emph{Lower block.} Because the policies differ, so do the visited
    states: without terrain information in the world model, the policy fails
    at most obstacles and experiences fewer hand and knee contacts. All models
    are therefore also evaluated on the same states, namely those visited by
    the policy of the first seed of our method.
\end{itemize}
On the common states, the ranking is unchanged and the gaps widen: under obstacle contact, the
8-step error of a world model conditioned on a height map is about twice that
of one conditioned on the probes, and that of a world model without terrain
information is about five times as large. Using a height map in the critic
leaves the input of the world model unchanged, and its error remains close to
that of our method in both blocks.

\begin{table}[!ht]
  \caption{\textbf{Open-loop root position error (cm) of the world models in
    the terrain ablation,} after 8 and 32 predicted steps, by contact class:
    no obstacle contact (Open), feet only (Feet), and hands, knees, or other
    body parts (Body). Means over three seeds.}
  \label{tab:terrain_world_model}
  \centering
  \small
  \begin{tabular}{@{}lcccccc@{}}
\toprule
 & \multicolumn{3}{c}{8 steps} & \multicolumn{3}{c}{32 steps} \\
\cmidrule(lr){2-4}\cmidrule(l){5-7}
Terrain representation & Open & Feet & Body & Open & Feet & Body \\
\midrule
\multicolumn{7}{@{}l}{\emph{On the states of each model's own policy}} \\
Body-centric probes (ours) & 0.21 & 0.28 & 0.48 & 2.75 & 3.37 & 4.64 \\
Height map in the critic & 0.20 & 0.25 & 0.49 & 2.24 & 2.85 & 4.49 \\
Height map in the world model & 0.26 & 0.43 & 0.76 & 3.15 & 4.16 & 6.09 \\
No terrain in the world model & 0.30 & 0.73 & 1.62 & 3.33 & 6.11 & 10.72 \\
\midrule
\multicolumn{7}{@{}l}{\emph{On the states of our first seed's policy}} \\
Body-centric probes (ours) & 0.23 & 0.30 & 0.60 & 2.97 & 3.80 & 6.13 \\
Height map in the critic & 0.22 & 0.30 & 0.69 & 2.40 & 3.44 & 6.99 \\
Height map in the world model & 0.29 & 0.54 & 1.22 & 3.37 & 5.41 & 11.81 \\
No terrain in the world model & 0.43 & 1.42 & 3.38 & 4.61 & 16.98 & 34.99 \\
\bottomrule
\end{tabular}

\end{table}

\FloatBarrier
\subsection{World-Model Gradient Accuracy}
\label{app:gradient}

\begin{figure}[!ht]
  \centering
  \includegraphics[width=\textwidth]{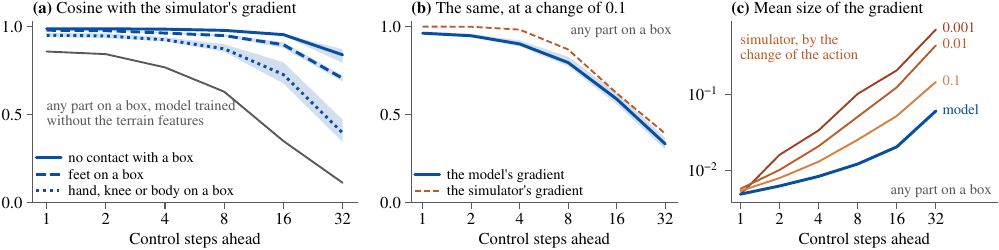}
  \caption{\textbf{Accuracy of the world-model gradient.} Up to eight steps
    ahead, the gradient of the world model closely matches that of the
    simulator; further ahead, the finite-difference gradient of the simulator
    itself depends on the perturbation size, and the gradient of the world
    model shows comparable directional agreement at the exploration scale.
    The gradient is that of the tracking
    reward summed over the next $k$ control steps with respect to the current
    action; cosine similarities are medians over states.
    (a)~Cosine similarity between the gradient of the world model and a
    central difference of the simulator with an action perturbation of 0.001,
    by contact class during the $k$ steps (mean and range over the world
    models of the three seeds). Gray: the world model trained without terrain
    features, for states with any body part on a box.
    (b)~For states with any body part on a box, cosine similarity with the
    difference of the simulator at a perturbation of 0.1, the scale of the
    exploration noise, for the gradient of the world model and for the
    simulator gradient of (a). (c)~For the same states, mean norm of the
    gradient of the world model and of the difference of the simulator at
    three perturbation sizes.}
  \label{fig:gradient}
\end{figure}

\Cref{tab:worldmodel} evaluates predictions, whereas the policy update relies
on the derivatives of the world model. To characterize these derivatives, we
compare the open-loop action gradients of the world model against
finite-difference estimates from the simulator (\cref{fig:gradient}). We find
that:
\begin{itemize}
  \item over short horizons, the gradient of the world model closely matches
    that of the simulator;
  \item over long horizons, the finite-difference gradient of the simulator
    itself becomes sensitive to the perturbation size, and the gradient of the
    world model shows comparable directional agreement at the exploration
    scale;
  \item the gradient norms of the world model have substantially lighter
    tails than the simulator's finite-difference estimates.
\end{itemize}

\paragraph{Protocol.}
The states are taken from the first five seconds of the 296 held-out clips,
executed by the visual policy of the first seed in the training simulator. We
sample 1{,}500 states, 500 each without box contact, with only the feet on a
box, and with another body part on a box, and discard 52 in which the root
deviates from the reference beyond the termination thresholds of
\cref{app:setting}. Each state is restored in MuJoCo
\citep{todorov2012mujoco} in double precision, which reproduces the root
position of the training simulator to within 0.004\,mm (median) over 32 steps.
The recorded actions of the following 32 control steps are replayed once
unperturbed and twice for each of the 29 action dimensions, with the first
action perturbed by $\pm\epsilon$. The resulting central difference
approximates the simulator's Jacobian of the state $k$ steps ahead with
respect to the first action, with the later actions held fixed. The Jacobian
of the world model is obtained by automatic differentiation of its rollout
from the same state under the same actions, with the terrain features
recomputed from its own predictions as in training. From each Jacobian, we
form the gradient of the tracking reward summed over the next $k$ steps with a
discount of 0.99, restricted to its dependence on the states; the critic
bootstrap and the survival weights of \cref{eq:objective} are omitted. The
contact classes are those of \cref{tab:worldmodel}. The world models of the
second and third seeds are differentiated on the same states. For the world
models, we additionally compute finite differences at $\epsilon = 0.1$, in the
same manner as for the simulator.

\paragraph{Short horizons.}
With $\epsilon = 0.001$, the median cosine similarity between the gradient of
the world model and that of the simulator one step ahead is 0.99 without box
contact, 0.98 with the feet on a box, and 0.95 with a hand, a knee, or another
body part on a box. Eight steps ahead, the corresponding values are 0.98,
0.95, and 0.87 (\cref{fig:gradient}(a)). For states with any body part on a
box, the world model trained without terrain features (\cref{tab:worldmodel})
attains 0.86 one step ahead and 0.63 eight steps ahead, compared with 0.97 and
0.92 for the world models of our method.

\paragraph{Long horizons.}
Over longer horizons the cosine similarity decreases, to 0.84, 0.71, and 0.40
at 32 steps for the three contact classes. This is not specific to the world
model: the finite difference of the simulator itself becomes dependent on
$\epsilon$. Two observations on the states with a body part on a box support
this. First, the two one-sided differences of the simulator at
$\epsilon = 0.01$, which coincide wherever the simulator responds linearly,
have a median cosine similarity of 0.94 after 8 steps, 0.33 after 16, and 0.02
after 32 for the joint positions. Second, the simulator gradient at
$\epsilon = 0.001$ has a cosine similarity of only 0.87, 0.62, and 0.39 with
the simulator's own difference at $\epsilon = 0.1$, the standard deviation of
the exploration noise. This behavior is expected for contact dynamics, where a
contact event that shifts to an earlier or later time step changes the outcome
by an amount that does not vanish with the perturbation
\citep{suh2022differentiable}.

The gradient of the world model attains 0.80, 0.59, and 0.33 with respect to
the same difference at $\epsilon = 0.1$ (\cref{fig:gradient}(b)). At the
scale explored during training, it therefore exhibits directional agreement
comparable to that of the simulator's small-perturbation finite difference. In
contrast to the simulator, the world model exhibits a highly consistent
gradient direction across these perturbation scales: the median cosine
similarity between its gradient and its own difference at
$\epsilon = 0.1$ is 1.00 at every horizon, and the cosine similarity exceeds
0.9 in at least 97\% of the states with a body part on a box, compared with
47\%, 26\%, and 6\% for the simulator after 8, 16, and 32 steps.

\paragraph{Magnitude.}
The two gradients have similar typical magnitudes but differ in their tails.
For states with a body part on a box, the median norm at 32 steps is 0.042 for
both. The mean norm is 0.061 for the world model, compared with 0.72, 0.44,
and 0.15 for the simulator at $\epsilon = 0.001$, 0.01, and 0.1
(\cref{fig:gradient}(c)). The difference of the simulator exhibits rare, large
values that grow as $\epsilon$ decreases, whereas the gradient norm of the
world model has a substantially lighter tail: the 99th percentile of the norm is 6.6 times the median for
the world model and 346 times the median for the simulator at
$\epsilon = 0.001$. Overall, the gradient of the learned world model is more
consistent in direction and lighter-tailed in magnitude than the simulator's
finite differences, while closely matching them over short horizons.

\FloatBarrier
\subsection{Muon vs.\ Adam}
\label{app:optimizer}

\begin{figure}[!ht]
    \centering
    \includegraphics[width=0.75\textwidth]{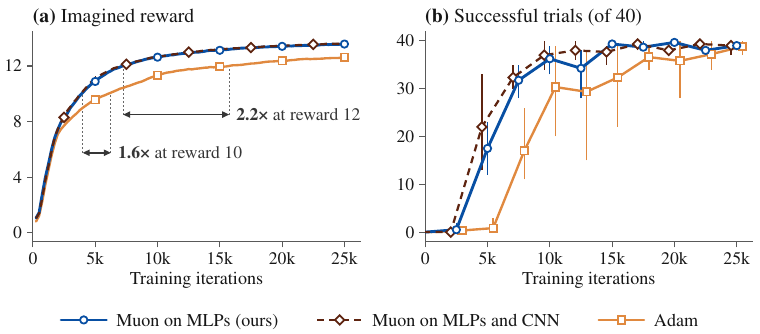}
    \caption{
        \textbf{Muon vs.\ Adam.}
        (a) Imagined reward and (b) successful trials
        on the \php{} benchmark versus training
        iterations.
        Arrows in (a) show the additional iterations
        Adam needs to reach each indicated mean reward.
        Labels give Adam's iteration count divided by ours.
        Markers and vertical bars show the mean and range
        across at least three runs. In (b), we offset them
        horizontally for clarity. We use up to four runs of
        our method, three with Muon also on the CNN, and up
        to six with Adam.
    }
    \label{fig:optimizer}
\end{figure}

Following recent advances in model-based humanoid motion tracking
\citep{dao2026instanttrack,chen2026blinkmimic}, our method adopts Muon
\citep{jordan2024muon} for all MLPs. We compare it with a variant that uses
Adam for all parameters. As shown in \cref{fig:optimizer}, Muon accelerates
policy learning at a negligible increase in iteration time: Adam requires
approximately $1.6$--$2.2\times$ as many training iterations to achieve
comparable imagined rewards. Applying Muon additionally to the convolutional
layers of the visual encoder does not yield noticeable improvements. These
observations suggest that the optimization benefits of Muon observed in
state-based humanoid motion tracking also extend to model-based visual policy
learning.

\FloatBarrier
\subsection{Unseen Terrain and Courses}
\label{app:generalization}

This section tests the final checkpoints of the three seeds of our method
outside the training distribution: on held-out clips whose obstacles are moved
or resized, and on newly generated courses. All results use the time-based
command schedule and the first unseen terrain variant unless stated otherwise.
For comparison, we report the state-based tracker (one seed), which observes the
reference motion but not the terrain change.

\paragraph{Moved and resized obstacles.}
We edit the terrain of each of the 185 held-out obstacle clips and keep its
commands and their timing unchanged. Every box is either moved along the
direction in which the reference passes it, by up to 40\,cm, or scaled in
height, by up to 20\%. Both edits lie outside the training range: the terrain
variants used in training never change the height of an obstacle and move it
along the path by a median of only 2\,cm (6\,cm at the 90th percentile).

\begin{figure}[!ht]
  \centering
  \includegraphics[width=0.75\textwidth]{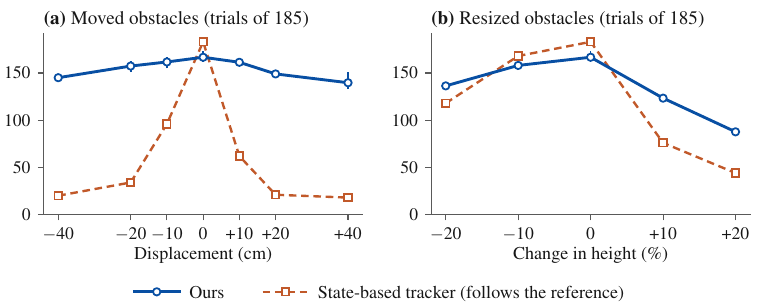}
  \caption{\textbf{Moved and resized obstacles.} Successful trials on the 185
    held-out obstacle clips when every obstacle is (a)~moved along the path
    (positive: farther away) or (b)~scaled in height, with the commands
    unchanged. Ours: mean and range over three seeds. State-based tracker: one
    seed.}
  \label{fig:generalization}
\end{figure}

\Cref{fig:generalization} shows the results. Our policy completes 161 to 162
trials with obstacles moved by 10\,cm and 140 to 145 with obstacles moved by
40\,cm, compared with 167 without the change. The tracker, which follows the
reference to where the obstacle was, drops from 183 trials to 62--96 and
18--20, respectively. The visual policy thus times its contacts from what it sees
rather than from the commands alone. Height is harder. The policy completes 158
trials with obstacles 10\% lower and 136 with obstacles 20\% lower, but only 123
with obstacles 10\% taller and 88 with obstacles 20\% taller (108 with the
progress-based schedule of \cref{app:kinds}). It does not reliably
reach higher than the motions it was trained on.

\paragraph{New courses.}
We generate five sets of new courses from the 16 obstacle types with the
procedure of \cref{app:data}. The first set uses the same settings as the
training courses and serves as a control. Three sets each change one property:
\begin{itemize}
  \item \emph{unseen pairs:} no obstacle follows one that it follows in any of
    the 406 training courses;
  \item \emph{new spacing:} the straight segment before an obstacle lasts 0.4 to
    3.0\,s instead of 1\,s;
  \item \emph{more obstacles:} a course has four or five obstacles instead of two
    or three.
\end{itemize}
The last set combines all three changes. As on the main benchmark, a course is
completed if the robot traverses all of its obstacles and finishes on its feet.

\begin{table}[!ht]
  \caption{\textbf{New courses.} Completed courses and traversed obstacles, in
    percent. Ours: mean over three seeds, with the min--max range in brackets.
    State-based tracker: one seed.}
  \label{tab:novel_courses}
  \centering
  \small
  \begin{tabular}{lccccc}
\toprule
 & & \multicolumn{2}{c}{Completed courses (\%)} & \multicolumn{2}{c}{Traversed obstacles (\%)} \\
\cmidrule(lr){3-4}\cmidrule(l){5-6}
Courses & Number & Ours & Tracker & Ours & Tracker \\
\midrule
As in training & 106 & 75.2 [67.5, 80.2] & 98.1 & 85.6 [81.0, 89.7] & 98.2 \\
Unseen pairs & 99 & 82.0 [73.7, 87.9] & 97.0 & 91.5 [87.8, 94.5] & 99.3 \\
New spacing & 102 & 72.1 [65.7, 78.4] & 94.1 & 84.6 [80.1, 89.4] & 97.0 \\
More obstacles & 92 & 58.0 [45.7, 67.9] & 91.3 & 79.6 [70.1, 86.4] & 95.2 \\
All three changes & 98 & 48.3 [38.8, 53.1] & 96.9 & 71.1 [63.5, 76.4] & 99.2 \\
\bottomrule
\end{tabular}

\end{table}

\Cref{tab:novel_courses} reports the results. Unseen pairs do not reduce the
completion rate relative to the control (82.0\% compared with 75.2\%), and new
spacing reduces it slightly (72.1\%). Longer courses are harder (58.0\%), since a
course fails if any of its obstacles does: the policy still traverses 79.6\% of
their obstacles. With all three changes, it completes 48.3\% of the courses and
traverses 71.1\% of the obstacles. The tracker, which is given the reference
motion of each new course, completes at least 91\% in every set, so the courses
themselves are feasible.

\FloatBarrier
\subsection{Command Following}
\label{app:commands}

\paragraph{Nominal values.}
A command specifies a direction and a gait rather than a speed, so we first
measure the motion associated with each command in the data. On the training
clips on open ground, we compute the forward speed along the heading and the
turn rate of the reference for every segment with a constant command, and
define the nominal values of a command as the medians over segments
(\cref{tab:commands_each}). Here and below, speeds and turn rates are averaged
over one stride of the commanded gait (0.96\,s when walking, 0.80\,s when
running), which removes the periodic variation within a stride. The backward
command does not occur on open ground and is omitted, which leaves the
standing command and ten moving commands.

\begin{table}[!ht]
  \caption{\textbf{Nominal and achieved command values.} Steady-state forward
    speed and turn rate (positive to the left) under each moving command:
    median of the reference motions, range over the three seeds of our method,
    and the released \php{} policy.}
  \label{tab:commands_each}
  \centering
  \small
  \setlength{\tabcolsep}{3pt}
  \begin{tabular}{lcccccc}
\toprule
 & \multicolumn{3}{c}{Forward speed (m/s)} & \multicolumn{3}{c}{Turn rate ($^\circ$/s)} \\
\cmidrule(lr){2-4}\cmidrule(lr){5-7}
Command & reference & ours & PHP & reference & ours & PHP \\
\midrule
Walk forward & 0.87 & 0.85--0.88 & 0.67 & 0 & $-$2 to 0 & $-$4 \\
Walk left 45 & 0.82 & 0.84--0.86 & 0.74 & 45 & 41 to 47 & 42 \\
Walk left 90 & 0.84 & 0.82--0.98 & 0.91 & 84 & 86 to 94 & 91 \\
Walk right 45 & 0.82 & 0.77--0.88 & 0.76 & $-$44 & $-$43 to $-$28 & $-$42 \\
Walk right 90 & 0.82 & 0.84--0.95 & 0.90 & $-$84 & $-$98 to $-$85 & $-$93 \\
Run forward & 2.09 & 2.15--2.30 & 2.09 & 0 & $-$1 to 0 & $-$1 \\
Run left 45 & 2.03 & 2.04--2.11 & 1.90 & 38 & 43 to 49 & 43 \\
Run left 90 & 1.70 & 1.69--1.79 & 1.72 & 89 & 89 to 92 & 92 \\
Run right 45 & 2.03 & 2.03--2.10 & 2.01 & $-$40 & $-$48 to $-$44 & $-$41 \\
Run right 90 & 1.70 & 1.56--1.75 & 1.57 & $-$89 & $-$90 to $-$88 & $-$91 \\
\bottomrule
\end{tabular}

\end{table}

\paragraph{Test clips.}
A test clip consists solely of a command schedule: its reference stands at
the starting position on flat ground, and the policy, which never observes
the reference, follows the schedule. Each clip begins with one second of
standing. We use three sets of clips:
\begin{itemize}
  \item \emph{Holds.} Each of the eleven commands is held for 8\,s (30 clips
    each), from which we measure the steady-state speed and turn rate.
  \item \emph{Changes.} One command is held for 4\,s and then another for
    4\,s, for all 110 ordered pairs (10 clips each). The response time to a
    command change is the time until the speed and turn rate are within
    0.2\,m/s and 15\,$^\circ$/s of the steady-state values of the policy under
    the new command and remain there for 0.5\,s.
  \item \emph{Random switching.} In 1{,}000 episodes of 20\,s, the command
    switches to a different random command every 1 to 3\,s.
\end{itemize}
The clips within a set differ only in the camera noise and latency. We
evaluate the final checkpoints of the three seeds of our method with the
camera model used in training, and the released \php{} policy under the same
conditions. As a point of reference for the response time, we measure it in
the same way on the training references: the policy imitates these motions,
and the motion matcher that generated them also requires time to change gait.

\begin{table}[!ht]
  \caption{\textbf{Command following without a velocity-tracking reward.}
    Steady-state forward speed error, as a percentage of the nominal speed of
    the command, and steady-state turn-rate error, each reported as the mean
    and the worst case over the ten moving commands; median response time over
    the 110 command changes and for the change from standing to running; and
    the number of random-switching episodes (of 1{,}000) in which the root
    height or tilt deviated from the standing reference beyond the termination
    thresholds. Ours: the three seeds. No policy fell in the 1{,}430 clips of
    holds and changes.}
  \label{tab:commands}
  \centering
  \small
  \setlength{\tabcolsep}{3pt}
  \begin{tabular}{lccccccc}
\toprule
 & \multicolumn{2}{c}{Speed error (\%)} & \multicolumn{2}{c}{Turn-rate error ($^\circ$/s)} & \multicolumn{2}{c}{Response time (s)} & Terminations \\
\cmidrule(lr){2-3}\cmidrule(lr){4-5}\cmidrule(lr){6-7}
Policy & mean & worst & mean & worst & median & stand to run & (of 1,000) \\
\midrule
Ours (three seeds) & 3.7 / 3.8 / 6.3 & 12 / 17 / 16 & 4.6 / 3.3 / 3.8 & 15 / 14 / 12 & 0.82 / 0.85 / 0.85 & 1.7 / 1.3 / 1.6 & 0 / 1 / 1 \\
Released PHP policy & 7.4 & 23 & 3.9 & 9 & 0.78 & 1.4 & 0 \\
Reference motions & -- & -- & -- & -- & 0.92 & 1.1 & -- \\
\bottomrule
\end{tabular}

\end{table}

\begin{figure}[!ht]
    \centering
    \includegraphics[width=0.48\textwidth]{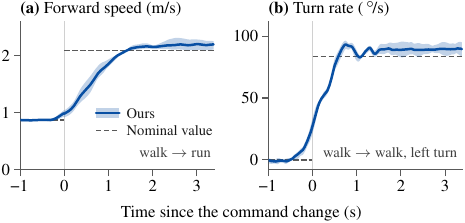}
    \caption{
        \textbf{Command following.}
        Response to a command change at time zero: (a) forward speed from walking
        to running, and (b) turn rate from walking
        straight to a left turn.
        Dashed lines indicate the command's nominal
        value in the reference motions.
    }
    \label{fig:command_following}
\end{figure}

\paragraph{Results.}
\Cref{tab:commands} summarizes the three sets, and \cref{tab:commands_each}
lists the individual commands. Averaged over the moving commands, the
steady-state speed error of our policies is 3.7 to 6.3\% of the nominal speed
and the turn-rate error is 3.3 to 4.6\,$^\circ$/s. The median response time is
0.82 to 0.85\,s, compared with 0.92\,s for the reference motions. The largest
lag relative to the references occurs for the transition from standing to
running (1.3 to 1.7\,s compared with 1.1\,s). The curves in
\cref{fig:command_following} are averaged over a one-stride window centered on
each time instant and over the ten clips of the command change, so a curve
begins to change about half a stride before the command change.

\FloatBarrier
\subsection{Cross-Simulator Evaluation}
\label{app:cross_sim}

\begin{figure}[!ht]
    \centering
    \includegraphics[width=0.58\linewidth]{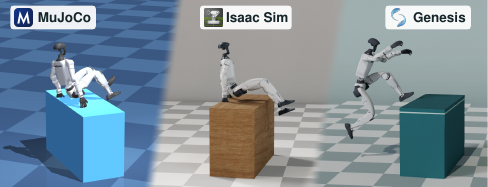}
    \caption{
        \textbf{Zero-shot transfer across simulators.}
        The same policy crossing an obstacle
        in MuJoCo, Isaac Sim, and Genesis.
    }
    \label{fig:cross_sim}
\end{figure}

\paragraph{Policy and clips.}
We export the final policy of the seed with the highest score on the main
benchmark (173 of 185 with the time-based schedule; the other two seeds score
162 and 165) to ONNX and run it independently of the training code. We
evaluate on the 185 held-out obstacle clips, 83 with a single obstacle and 102
courses, on one unseen terrain variant, with the recorded commands of each
clip issued on the time-based schedule. Each clip is run three times in every
condition; a given repeat of a clip uses the same random seed in all
conditions, so that conditions are compared on paired trials. Trials are
scored as in the main benchmark.

\paragraph{Simulators.}
We evaluate the exported policy in three simulation backends: MuJoCo 3.16 on
the CPU, Genesis 1.4.6 with its rigid-body solver on the GPU, and Isaac Sim
5.1 with PhysX (TGS solver) on the CPU. All three load the same exported robot
model: the Unitree G1 with 29 joint position targets and the exported gains
and effort limits, with a sliding friction coefficient of 1.0 for the robot's
contacts with the ground and the boxes. We read back the mass, center of mass,
and principal inertias of all 30 links from each engine and verified them
against the exported model. The control frequency is 50\,Hz and the physics
time step is 5\,ms.

\paragraph{Depth.}
In each simulator, the policy is run once with depth images from our renderer,
computed from the simulator state as in training, and once with depth images
from the simulator's native camera: RTX rendering in Isaac Sim and the Madrona
batch renderer in Genesis. The native depth is rendered to the image plane at
a higher resolution and resampled to the $58 \times 87$ input resolution of
the policy. Both sources are subject to the same per-episode camera pose
perturbation, the same pixel noise, and the same latency of three to four
control steps. On the poses of one recorded vault, without noise or latency,
the native depth differs from that of our renderer by 0.7\,cm on average in
Isaac Sim and by 1.8\,cm in Genesis, and 99.4\% and 98.6\% of the pixels agree
to within 5\,cm.

\begin{table}[!ht]
  \caption{\textbf{Cross-simulator results.} Successful trials (of 185, mean
    of three repeats) with depth from our renderer and from the simulator's
    native camera, and the change in success rate between the two in
    percentage points. Confidence intervals are percentile bootstraps over
    clips (20{,}000 resamples), keeping the repeats and both depth sources of
    a clip together.}
  \label{tab:cross_sim}
  \centering
  \small
  \begin{tabular}{lccc}
\toprule
 & \multicolumn{2}{c}{Successful trials (of 185)} & \\
\cmidrule(lr){2-3}
Simulator & Our renderer & Native camera & Change (pp, 95\% CI) \\
\midrule
MuJoCo & 165.7 & -- & -- \\
Genesis & 157.3 & 154.3 & $-1.6\;[-4.5, +1.1]$ \\
Isaac Sim & 138.3 & 135.0 & $-1.8\;[-5.4, +1.8]$ \\
\bottomrule
\end{tabular}

\end{table}

\paragraph{Results.}
\Cref{tab:cross_sim} compares the two depth sources; the results in
\cref{tab:cross_sim_main} are those obtained with our renderer. Switching to
the native camera changes the success rate by less than two percentage points
in both simulators, and both confidence intervals include zero. Relative to
MuJoCo with the same depth source, the success rate is 4.5 percentage points
lower in Genesis (95\% confidence interval 2.0 to 7.2) and 14.8 points lower
in Isaac Sim (10.3 to 19.3). Of the 555 trials per condition, single-obstacle
clips account for 8 failures in MuJoCo, 9 in Genesis, and 32 in Isaac Sim, and
courses for 50, 74, and 108.

\clearpage
\subsection{Additional Hardware Demonstrations}
\label{app:hardware}

All trials used an overhead tether. The box in \cref{fig:hardware_depth} is
50.8\,cm high and 76.2\,cm wide. For each frame in that figure, we used the
image age logged at the nearest control step to identify the depth input.
Median image age was 72.0\,ms for the vault and 71.1\,ms for the climb,
within the training range of 60--80\,ms (\cref{sec:method:practical}).

\begin{figure}[!ht]
    \centering
    \includegraphics[width=0.92\linewidth]{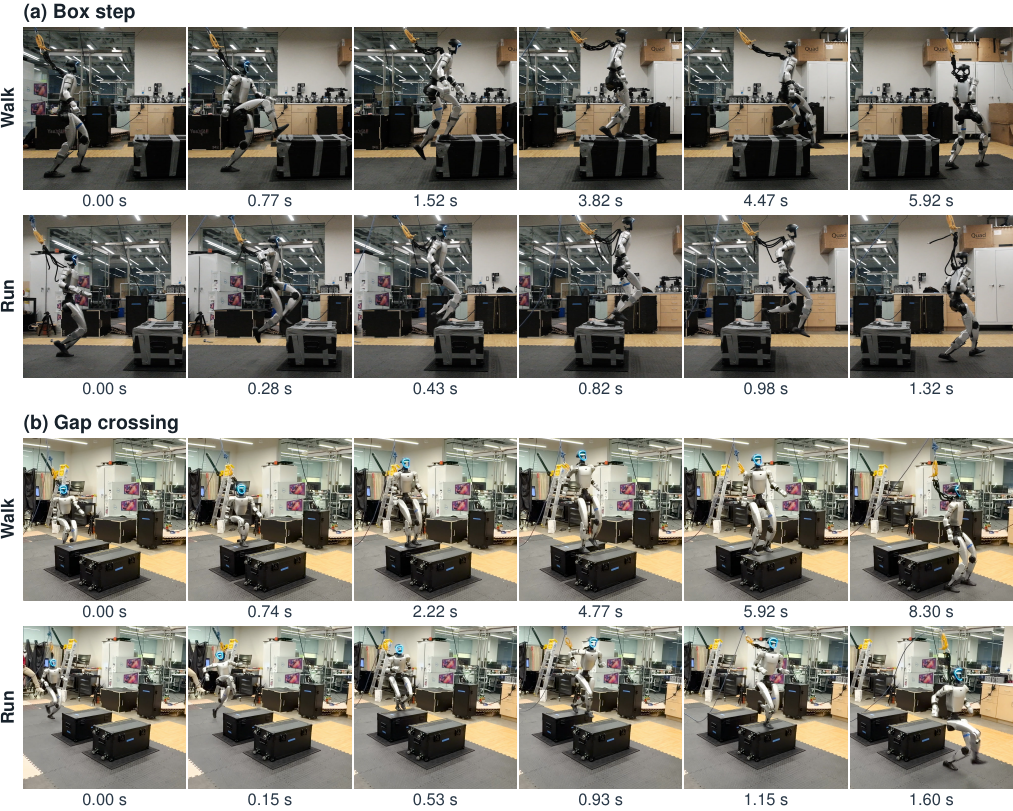}
    \caption{\textbf{Walking and running on the Unitree G1.}
    In (a), the box orientation differs between trials. In (b), the G1 plants
    both feet on the first platform in walk mode and crosses in one stride in
    run mode. Times start at the first frame in each row.}
    \label{fig:hardware_modes}

    \medskip
    \includegraphics[width=0.92\linewidth]{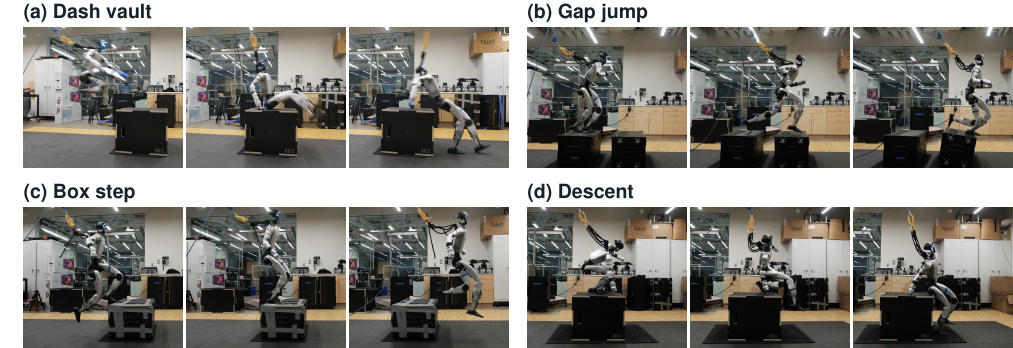}
    \caption{\textbf{Additional hardware sequences.}
    Panels (a)--(c) show separate running trials. The vault uses a different
    checkpoint from \cref{fig:hardware_depth}a. In (b), the landing platform
    tilts under load. Panel (d) shows the descent after the climb in
    \cref{fig:hardware_depth}b.}
    \label{fig:other_trials}
\end{figure}

\end{document}